\documentclass[10pt,twocolumn,letterpaper]{article}
\usepackage[T1]{fontenc}
\usepackage[pagenumbers]{cvpr}
\usepackage{amsmath,amssymb,bm}
\usepackage{booktabs,multirow,tabularx}
\usepackage{graphicx,xspace}
\usepackage{enumitem}
\usepackage{microtype}
\setlist[itemize]{leftmargin=*,topsep=3pt,itemsep=2pt,parsep=0pt}
\newcommand{\method}{RoboWorld4D\xspace}
\newcommand{\R}{\mathbb{R}}
\newcommand{\E}{\mathbb{E}}
\newcommand{\vx}{\mathbf{x}}
\newcommand{\vu}{\mathbf{u}}
\newcommand{\va}{\mathbf{a}}
\newcommand{\ve}{\mathbf{e}}
\newcommand{\vb}{\mathbf{b}}
\newcommand{\vlambda}{\boldsymbol{\lambda}}
\newcommand{\mX}{\mathbf{X}}
\newcommand{\vr}{\mathbf{r}}
\newcommand{\sg}{\operatorname{sg}}
\newcommand{\diag}{\operatorname{diag}}
\newcommand{\sigmoid}{\operatorname{sigmoid}}
\DeclareMathOperator*{\argmin}{arg\,min}

\usepackage{tikz}
\usepackage{colortbl}
\definecolor{grpgrey}{rgb}{0.52,0.57,0.62}
\definecolor{grpred}{rgb}{0.75,0.22,0.17}
\definecolor{cvprblue}{rgb}{0.21,0.49,0.74}
\usepackage[pagebackref,breaklinks,colorlinks,allcolors=cvprblue]{hyperref}
\title{RoboWorld4D: A Coherent 4D World Model Toward Real-Time Scene Forecasting for Robotic Manipulation}
\newcommand{\afflogo}[3]{\raisebox{#2}{\includegraphics[height=#1]{#3}}\hspace{0.25em}}
\author{
Penglin Li$^{1,*}$\quad Weihang Li$^{1,2,*}$\quad Wanli Ma$^{3,\dagger}$\quad Qizhen Ying$^{4}$\\
Yuan Feng$^{1}$\quad Brian Sheil$^{3}$\quad Guangming Wang$^{3,\dagger}$\quad Benjamin Busam$^{1,2}$\\
{\small $^{1}$\afflogo{0.80em}{-0.06em}{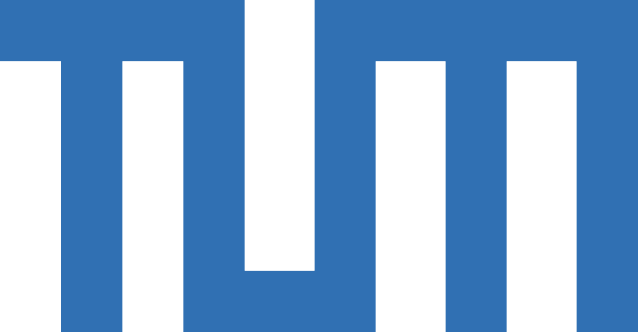}Technical University of Munich\quad $^{2}$\afflogo{0.50em}{0.08em}{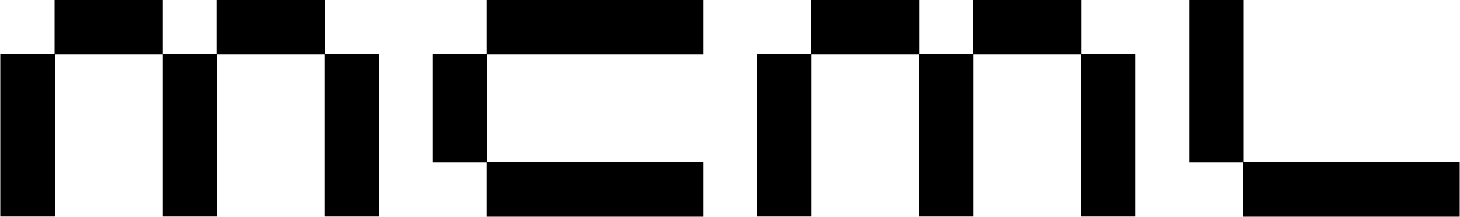}MCML\quad $^{3}$\afflogo{1.05em}{-0.18em}{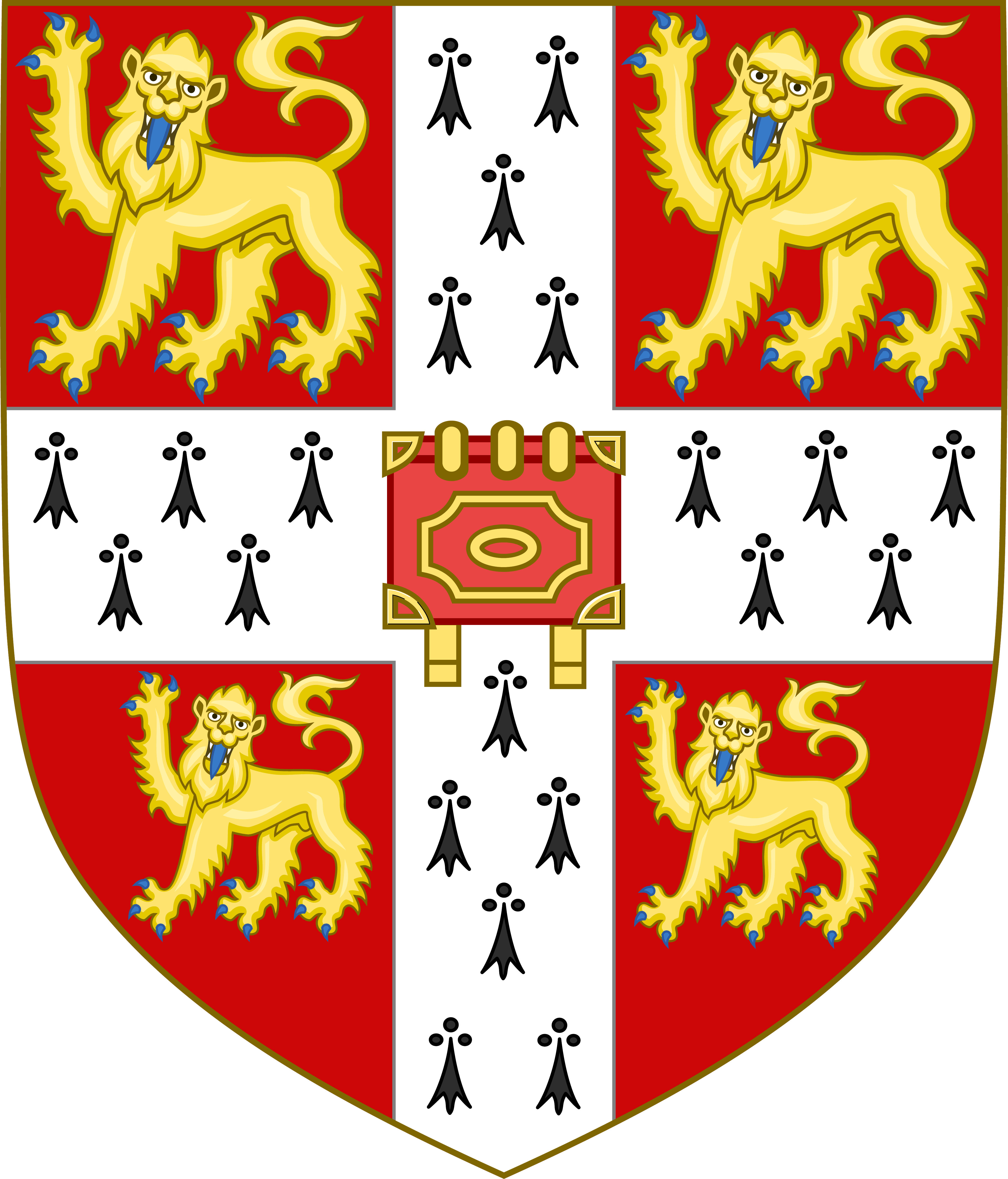}University of Cambridge\quad $^{4}$\afflogo{1.10em}{-0.20em}{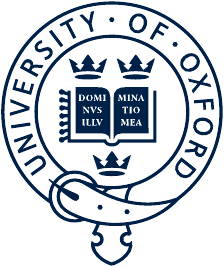}University of Oxford}\\[-2pt]
{\footnotesize $^{*}$Equal contribution\quad $^{\dagger}$Corresponding authors}\\[-2pt]
{\footnotesize\ttfamily \{penglin.li,weihang.li,yuan.feng,b.busam\}@tum.de}\\[-3pt]
{\footnotesize\ttfamily \{wm369,bbs24,gw462\}@cam.ac.uk\quad qizhen.ying@exeter.ox.ac.uk}
}
\begin{document}
\twocolumn[{
\renewcommand{\twocolumn}[1][]{#1}
\maketitle
\begin{center}
\vspace{-18pt}
\includegraphics[width=\textwidth]{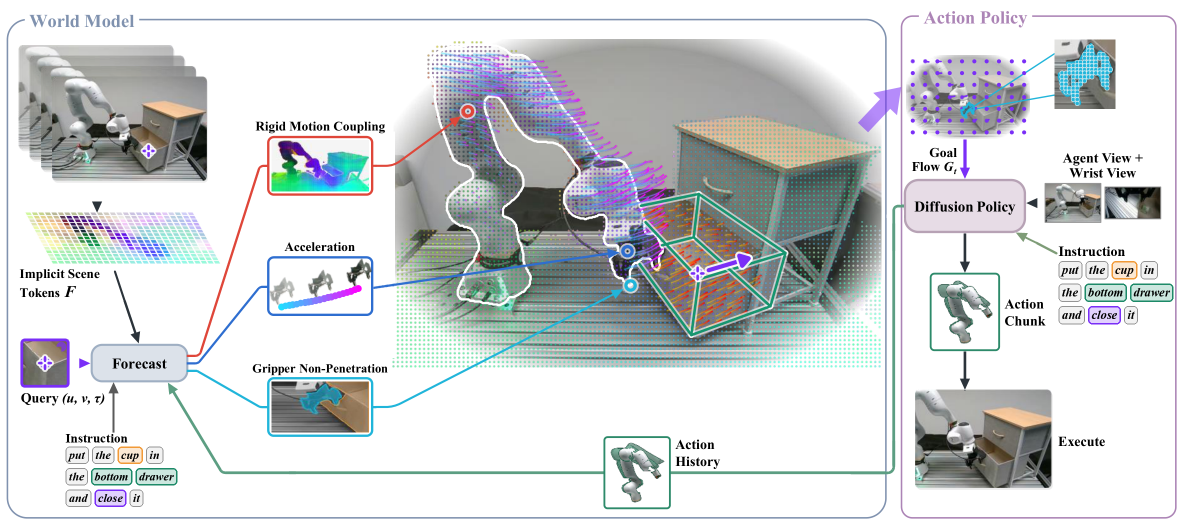}
\captionsetup{hypcap=false}
\captionof{figure}{\textbf{RoboWorld4D learns coherent future motion guidance for robotic policy.}
By separating scene encoding ($F$) from trajectory decoding, \method\ predicts metric 3D point trajectories at arbitrary query locations $(u,v,\tau)$, focusing computation selectively on interacting bodies.
Rigid Motion Coupling (RMC) estimates motion affinities (visualized by point colors) and projects predictions towards shared rigid transformations, capturing intrinsic rigid dynamics without object masks.
The resulting 3D goal flow $G_t$ directly guides a closed-loop action policy.}
\label{fig:teaser}
\vspace{4pt}
\captionsetup{hypcap=true}
\end{center}
}]
\begin{abstract}
Predictive world models for robotic manipulation face a trade-off between computational cost and physical fidelity.
While generative video and latent models require heavy computation and lack metric 3D precision, point-based approaches either compute dense flow across static backgrounds or track isolated query points without capturing the coherent motion of interacting scenes.
We introduce \method, a 4D world model that predicts metric 3D scene motion at arbitrary query locations in a single feed-forward pass.
By separating scene encoding from trajectory decoding, \method\ focuses computation selectively on interacting bodies.
To capture the intrinsic co-motion of the physical world without object masks, we introduce Rigid Motion Coupling (RMC), which estimates pairwise motion affinities and pulls point predictions towards shared rigid motions via differentiable registration.
\method\ integrates physically coherent trajectories as an explicit 3D goal flow to guide a closed-loop action policy.
Across simulation benchmarks, \method\ achieves success rates of 96.1\% on LIBERO and 87.2\% on ManiSkill3 while running nearly 20$\times$ faster than Diffusion Transformer-based baselines.
On a Franka arm, \method\ turns coherent 3D scene forecasts into real-time guidance at 10\,Hz, outperforming the evaluated real-world baselines in success rate and efficiency, with a success rate exceeding that of the Diffusion-Transformer baseline by over 2$\times$.
Project page: \href{https://cnlintum.github.io/RoboWorld4D/}{cnlintum.github.io/RoboWorld4D}.

\end{abstract}
\section{Introduction}
\label{sec:intro}

Robotic manipulation benefits significantly from predictive foresight: anticipating how a physical scene evolves under candidate actions provides structured geometric guidance that connects visual perception to action policies~\citep{finn2017foresight,wen2024atm,lin2026roboflow4d}.
In robotic manipulation, predicting how objects and surfaces will move in 3D space provides an explicit geometric guide for physical interactions.

However, existing geometry-grounded world models face a persistent trade-off between computational cost and physical coverage. Full-scene models track dense points across the entire observation~\citep{huang2026pointworld}, but dense tracking spends most of its computation on static backgrounds and reaches the robot only through sampling-based planning with an explicit cost function.
Conversely, sparse trajectory models forecast motion only for pre-selected keypoints---often on the robot gripper alone~\citep{lin2026roboflow4d}---leaving the physical response of manipulated objects and the environment unmodeled.
Generative video and latent alternatives~\citep{yang2024unisim,sun2026omegaeva} avoid point tracking, but their heavy backbones introduce latency and lack metric 3D coordinates for spatial reasoning.
Crucially, simply distributing unconstrained point queries across the scene remains insufficient: without spatial coupling, independently predicted coordinates drift over time, deforming interacting surfaces.

To address this representation dilemma, we introduce \textbf{\method}, a query-centric 4D geometric world model for robotic manipulation (Figure~\ref{fig:teaser}).
Instead of committing to fixed dense grids or rigid keypoint subsets, \method\ reframes robotic foresight as continuous, on-demand 4D trajectory decoding.
By amortizing visual history encoding once, \method\ decodes continuous metric 3D trajectories, visibility, and position uncertainties for arbitrary space-time query points in a single feed-forward pass.
This formulation allocates predictive compute at deployment to task-relevant surfaces---such as the gripper, manipulated objects, and key contact regions---evaluating hundreds of points in only 26\,ms from monocular RGB without depth sensors.

Predicting point queries independently, however, ignores that points on a solid object must move together. Without constraints, uncoupled coordinate predictions often violate surface rigidity, causing physical objects to unnaturally stretch, drift, and deform over time.
In physical manipulation, interacting bodies undergo piecewise rigid transformations: points lying on the same object share an underlying $\mathrm{SE}(3)$ motion across space and time.
To capture this intrinsic dynamic structure without requiring object segmentation masks or CAD models, we propose {Rigid Motion Coupling (RMC)} (Section~\ref{sec:physics}).
RMC learns a latent co-motion space and dynamically projects point forecasts towards shared rigid transformations via precision-weighted differentiable registration, promoting whole-scene physical motion coherence without object masks.

These physically coupled trajectories form an explicit 3D scene goal flow that directly conditions a closed-loop action policy.
Because \method\ forecasts in 26\,ms, the goal flow is refreshed after each executed action chunk, realizing reactive closed-loop guidance at the 10\,Hz control frequency of the robot.
We test \method\ on four LIBERO suites, three ManiSkill3 tasks and four real-robot tasks.
Removing RMC raises the prediction error by nearly a quarter (Table~\ref{tab:scratch_ablations}), suggesting that rigid constraints help prevent surface distortion.
With fewer than half a billion parameters, \method\ w/ DP reaches 96\% on LIBERO, surpassing multi-billion-parameter models such as $\pi_0$ and UniVLA; \method\ w/ DiT reaches 87\% on ManiSkill3. Its forecasts run nearly 20$\times$ faster than RoboFlow4D.
On a real Franka FR3, \method\ controls the robot at 10\,Hz and more than doubles the success of both the Diffusion Policy and the DiT baseline.

In summary, our key conceptual and technical contributions are:
\begin{enumerate}
    \item \textbf{Query-centric 4D forecasting of gripper and objects.} \method\ is an end-to-end 4D geometric world model that predicts metric 3D point trajectories on demand, for both the gripper and the manipulated objects in a single pass, allowing query density and spatial placement to be dynamically configured at deployment.
    \item \textbf{Physically coherent motion learning.} Rigid Motion Coupling (RMC) combines learned affinities and differentiable registration to keep the predicted scene motion coherent without object masks. Perturbing the forecast shows why coherence matters: errors that break it hurt a forecast-guided policy more than an equally large shared offset.
    \item \textbf{Goal-flow-guided real-time control.} We present a closed-loop manipulation framework conditioned on coherent 4D scene goal flow, achieving a 10\,Hz control rate on a physical Franka robot and the highest average LIBERO success among the methods with fewer than 1\,B parameters in Tables~\ref{tab:libero_benchmark} and~\ref{tab:libero_published}.
\end{enumerate}

\section{Related Work}
\label{sec:related}
\paragraph{World models for robotic manipulation.}
Manipulation world models forecast how a scene evolves, often conditioned on the robot's actions, and represent the future either as images~\citep{finn2017foresight,yang2024unisim} or as explicit geometry such as rigid motions, particles or Gaussians~\citep{byravan2017se3nets,li2019dpinets,sanchez2020gns,lu2025gwm}.
PointWorld predicts per-pixel 3D flow from RGB-D observations and plans with it~\citep{huang2026pointworld}, and recent methods learn scene prediction and action generation jointly, converting the predicted geometry into commands, using it only as a training target or keeping it latent~\citep{park2026pointwam,wang2026unitas,tao2026foreact3d,sun2026omegaeva,xiong2026geomvla}.
\method\ instead forecasts metric 3D trajectories from RGB images and passes them to a policy as an explicit goal flow.

\paragraph{Motion guidance for policies.}
Predicted point motion is a transferable action target: articulation flow~\citep{eisner2022flowbot3d,zhang2023flowbotpp}, future tracks of arbitrary points~\citep{wen2024atm,bharadhwaj2024track2act} and language-conditioned 3D object flow~\citep{yuan2025generalflow,zhi2025flowaction} guide visuomotor policies, and RoboFlow4D conditions a policy on predicted gripper flow~\citep{lin2026roboflow4d}.
In these methods, the guided points are chosen by a fixed rule, typically on the gripper or on a single object.
ATK selects a minimal set of task-relevant 2D keypoints in the current image as input to a policy~\citep{zhang2025atk}; instead, we predict future 3D points at deployment.

\paragraph{4D geometry, tracking and prediction.}
Choosing forecast points at deployment requires a model that can be queried at arbitrary pixel locations. Point trackers establish correspondence across observed frames~\citep{doersch2023tapir,karaev2024cotracker,xiao2024spatialtracker}, and feed-forward geometry foundation models recover geometry for static and dynamic image collections~\citep{wang2024dust3r,zhang2025monst3r}.
D4RT encodes a video once and decodes independent space--time queries for dynamic reconstruction~\citep{zhang2026d4rt}.
\method\ keeps this query interface but predicts positions beyond the reconstruction, conditioned on robot actions.
Learned rigid-motion embeddings associate points that move together~\citep{teed2021raft3d,xiao2024spatialtracker}; our Rigid Motion Coupling (RMC) combines such an affinity with a weighted rigid registration~\citep{gojcic2021rigid} so that the forecasts of co-rigid points stay coherent, without object labels.

\section{Method}
\label{sec:method}
\begin{figure*}[t]
  \centering
  \includegraphics[width=\linewidth]{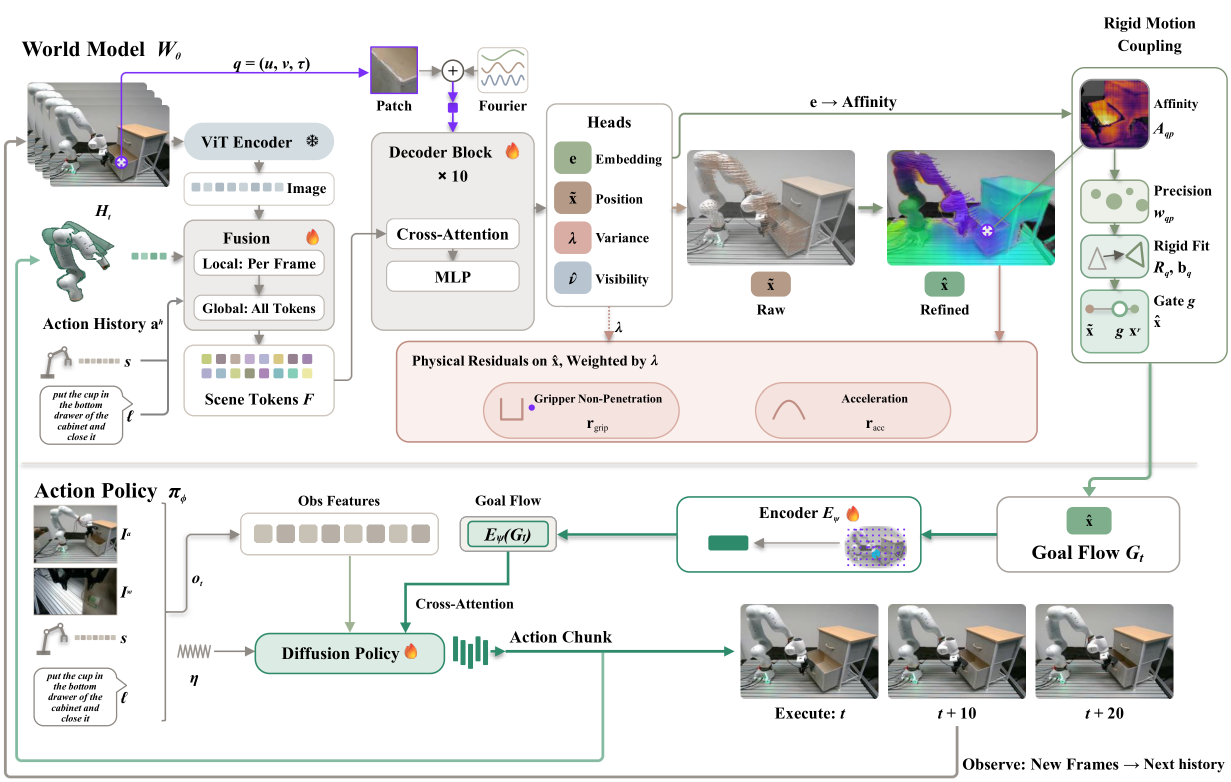}
  \caption{\textbf{RoboWorld4D pipeline.}
  \emph{Top:} four-frame agent-view history $H_t$, action history $\va^h_t$, robot state $s_t$ and the instruction $\ell$ are fused into scene tokens $F$.
  Each query point $q=(u,v,\tau)$, together with its local RGB patch, is decoded into the rigid embedding $\ve$, 3D positions $\widetilde{\vx}$, uncertainty $\vlambda$ and visibility $\widehat{\nu}$; Rigid Motion Coupling (RMC) refines the positions to $\widehat{\vx}$ through affinity, precision weights, per-query rigid fits and gate $g$ (the figure omits the time index $\tau$).
  Gripper non-penetration $r_{\mathrm{grip}}$ and acceleration $\vr_{\mathrm{acc}}$ are training-only residuals.
  \emph{Bottom:} queried goal flow $G_t$ and its encoding $E_\psi(G_t)$ guide the diffusion policy through cross-attention adapters and sample the action chunk $\va_t$.
}
  \label{fig:pipeline}
\end{figure*}

\subsection{Problem Formulation}
\label{sec:formulation}
We formulate manipulation as a flow-guided closed-loop action policy in a receding horizon.
At decision step $t$, the policy observes $o_t=(I^{a}_{t-1:t},I^{w}_{t-1:t},s_{t-1:t},\ell)$, consisting of two-step agent-view and wrist RGB images $I^a,I^w$, the robot state $s$ and the language instruction $\ell$.
It outputs an action chunk $\va_t\in\R^{M\times7}$ of six-dimensional end-effector increments and a gripper toggle command.

The world model (WM) $W_\theta$ acts as a metric 3D motion predictor. It receives the agent-view frame history $H_t=\{I^{a}_{t-n+1},\ldots,I^{a}_t\}$ ($n=4$ frames), the current robot state $s_t$, instruction $\ell$, and the action history $\va^h_t\in\R^{M\times7}$ of the $M$ most recently executed actions.
Instead of decoding dense voxels or global point clouds, $W_\theta$ operates over an arbitrary query set $Q=\{\vu_q\}_{q=1}^{|Q|}\subset[0,1]^2$ of 2D pixel coordinates chosen on the reference frame $I_t^a$ at deployment (Section~\ref{sec:policy}).
Given query pixel $\vu_q\in Q$ and relative target time $\tau\in\R$ ($\tau=0$ is the current time), the WM predicts:
\begin{equation}
 \big(\widetilde{\vx}_{q,\tau},\,\vlambda_{q,\tau},\,\widehat{\nu}_{q,\tau},\,\ve_{q,\tau}\big)
 = W_\theta(H_t,\,\va^h_t,\,s_t,\,\ell;\,\vu_q,\,\tau),
 \label{eq:forecast}
\end{equation}
where $\widetilde{\vx}_{q,\tau}\in\R^3$ is an unconstrained 3D position in the robot base frame, $\vlambda_{q,\tau}\in\R^3$ denotes coordinate-wise log variances, $\widehat{\nu}_{q,\tau}\in[0,1]$ is the visibility probability, and $\ve_{q,\tau}\in\R^D$ is a rigid co-motion embedding.
Rigid Motion Coupling (RMC, Section~\ref{sec:physics}) dynamically couples all queries across the scene via $\ve_{q,\tau}$ and weighted Kabsch registration, refining raw positions $\widetilde{\vx}_{q,\tau}$ into rigidly coherent coordinates $\widehat{\vx}_{q,\tau}$. For control, $\va^h_t$ is the $M$ most recent actions. As in RoboFlow4D~\citep{lin2026roboflow4d}, a task is split into \emph{stages} where the gripper command switches between open and close, and the WM is queried at $K=20$ \emph{keyframes} $\tau_1<\cdots<\tau_K$, expressed as fractions of the remaining stage ($\tau_K=1$ at its end) and denser towards it; the WM thus predicts when and where the stage ends, and the boundary need not be known at test time.
The refined positions at the keyframes form the \emph{goal flow} $G_t=\{\widehat{\vx}_{q,\tau_k}\}_{q\in Q,\,k\le K}$, which tells the policy where the queried points will move to complete the stage.
The policy $\pi_\phi$, a diffusion model with parameters $\phi$, samples the next chunk from Gaussian noise $\eta$,
\begin{equation}
 \va_t=\pi_\phi\big(o_t,\,E_\psi(G_t);\,\eta\big),
 \label{eq:policy}
\end{equation}
where the encoder $E_\psi$ conditions it on the goal flow (Section~\ref{sec:policy}); the executed part of $\va_t$ becomes the next action history (Figure~\ref{fig:pipeline}).
In a second, fixed-horizon mode that shares all weights, $\va^h_t$ is the chunk about to be executed and $\tau$ spans the next $M$ steps; this mode serves only to measure forecast accuracy (Section~\ref{sec:realworld}).

\subsection{Scene Encoding and Query Decoding}
\label{sec:forecast}
A frozen ViT-Tiny encoder in the DeiT-Tiny configuration~\citep{touvron2021deit}, distilled from DINOv3 features~\citep{simeoni2025dinov3}, encodes the images with feature width 192, and a frozen SigLIP text tower followed by a trainable projection encodes the instruction.
Two trainable fusion layers combine the history, action, robot-state and instruction tokens into scene tokens $F$.
Each query is embedded from Fourier features of its pixel and time, together with a local RGB patch around the pixel.
The query token then passes through a 768-dimensional, ten-layer decoder.
In every layer the query token cross-attends to $F$ and passes through an MLP; queries attend neither to each other nor across target times, so the decoder processes each query on its own, and only RMC (Section~\ref{sec:physics}) couples them.
Output heads predict the four quantities of Eq.~\ref{eq:forecast}.
The WM has 240M parameters, of which 124M are trained; the image and text encoders (116M) stay frozen.
It is pretrained jointly on LIBERO and ManiSkill3 and then fine-tuned on each LIBERO suite and on ManiSkill3; per-dimension metric-increment ratios rescale actions into common units, and a platform embedding identifies the controller.

\subsection{Learning Rigid Motion Coupling}
\label{sec:physics}
Points on the same rigid body share one motion, and a policy that relies on the forecast is most sensitive to errors that break this coherence (Section~\ref{sec:coherence}).
RMC couples the forecasts of co-moving points, i.e., points that undergo the same rigid motion such as points on one object, through the learned embeddings, so that they move as one rigid body.
Inspired by RAFT-3D~\citep{teed2021raft3d}, which softly groups pixels into rigid objects through learned embeddings, and by the rigidity embedding of SpatialTracker~\citep{xiao2024spatialtracker}, we define the affinity between queries $q$ and $p$ as in RAFT-3D, $A_{qp,\tau}=2\sigmoid(-\|\ve_{q,\tau}-\ve_{p,\tau}\|_2^2)$.
With $\bar{\lambda}_{p,\tau}$ the mean log variance over the three coordinates and $\sg$ the stop-gradient operator, each neighbor receives the precision weight $w_{qp,\tau}=A_{qp,\tau}\exp[-\sg(\bar{\lambda}_{p,0}+\bar{\lambda}_{p,\tau})]$, and each query finds the rigid motion that best explains how its high-affinity neighbors move from the current time to $\tau$:
\begin{equation}
 (R_{q,\tau},\vb_{q,\tau})=
 \argmin_{R\in\mathrm{SO}(3),\,\vb\in\R^3}
 \sum_p w_{qp,\tau}\|R\widetilde{\vx}_{p,0}+\vb-\widetilde{\vx}_{p,\tau}\|_2^2
 \label{eq:kabsch}
\end{equation}
where $\widetilde{\vx}_{p,0}$ is the position of query $p$ at the current time ($\tau=0$) and $(R_{q,\tau},\vb_{q,\tau})$ are the rotation and translation that best map the current positions to time $\tau$; this weighted least-squares problem has a closed-form solution through one singular value decomposition, the weighted Kabsch algorithm~\citep{gojcic2021rigid,li2024rigidflowpp}.
A learned scalar gate $g$, initialized to zero, mixes the rigid prediction $\vx^{r}_{q,\tau}=R_{q,\tau}\widetilde{\vx}_{q,0}+\vb_{q,\tau}$ into the unconstrained one, $\widehat{\vx}_{q,\tau}=\widetilde{\vx}_{q,\tau}+g(\vx^{r}_{q,\tau}-\widetilde{\vx}_{q,\tau})$.

Two physical residuals complement RMC during training: while RMC keeps co-moving points consistent with each other, the acceleration residual keeps each trajectory smooth in time, and the non-penetration residual keeps scene points out of the gripper.
The gripper non-penetration residual $r_{\mathrm{grip}}$ is the penetration depth of a scene point inside the gripper collision bodies and zero outside them, so contact is allowed; points on the robot itself are excluded.
The acceleration residual $\vr_{\mathrm{acc}}$ is the second finite difference of a trajectory in physical time and penalizes temporal jitter.
Each residual is treated as a virtual zero observation~\citep{bastek2025physics}; first-order propagation of the predicted diagonal position variances gives a detached residual variance, and $\mathcal{L}_{\mathrm{phys}}$ sums the variance-normalized squared residuals.

\subsection{Training Objectives}
\label{sec:objectives}
For a target $\vx^*$, the heteroscedastic Gaussian negative log-likelihood~\citep{kendall2017uncertainties} of the refined position is
\begin{equation}
 \mathcal{L}_{\mathrm{pos}}=
 \E_{q,\tau}\!\left[
 \frac12\sum_{i=1}^{3}
 \left((x^*_i-\widehat{x}_i)^2\exp(-\lambda_i)+\lambda_i\right)
 \right],
 \label{eq:data}
\end{equation}
over the query/time pairs at which the point is visible, and visibility is trained with binary cross-entropy $\mathcal{L}_{\mathrm{vis}}$.
The training objective is $\mathcal{L}_{W}=\mathcal{L}_{\mathrm{pos}}+\mathcal{L}_{\mathrm{vis}}+\mathcal{L}_{\mathrm{phys}}$; each term is averaged over the valid entries with query-importance weights.
Training queries are distinct pixels: 30\% inside the gripper region, located by forward kinematics, 35\% on log-polar rings around it, and the rest uniformly over the remaining image; the importance weights correct for the sampling probabilities.
Because the actions move the gripper directly and its motion is the fastest and hardest to forecast, the position term up-weights queries near the gripper and, on ManiSkill3, the gripper at the stage end; the input actions are perturbed with small noise during training.

\subsection{Goal-Flow-Conditioned Policy}
\label{sec:policy}
We use a diffusion policy~\citep{chi2024diffusion} with either a temporal U-Net or a DiT denoiser~\citep{hou2025dita} as our action generation backbones.
Following 3PoinTr~\citep{hung2026pointr}: the trajectory of each query over the keyframes becomes one token through an MLP, four learned Perceiver IO queries~\citep{jaegle2022perceiverio} compress the tokens of all queries into four plan tokens, and zero-initialized residual cross-attention adapters in every denoiser block read them.
It minimizes the denoising loss on demonstration actions, conditioned on the goal flows that the frozen WM predicts at each demonstration state from the actions executed before it, so that the policy is trained on the same kind of forecasts it receives at test time rather than on ground-truth trajectories.
The policy can be initialized from a policy trained on the same demonstrations without the goal flow; because the goal-flow adapters are zero-initialized, training then starts from that policy, and all weights are fine-tuned.
A prefix of each predicted chunk is executed and becomes the next action history. The default layout has 366 queries: 128 points of a regular image grid, 128 foveal points on eight rings centered on the projected gripper, and 110 points on the gripper itself.
During policy training, each sample keeps a random subset of this layout, drawn from six families (grid, foveal, gripper and their combinations), so that one trained policy accepts any subset of the layout at deployment.

\section{Experiments}
\label{sec:experiments}
We first compare the forecasts of \method\ with RoboFlow4D in accuracy and cost (Section~\ref{sec:forecast_rf4d}).
We then examine the physical coherence of the forecast: how errors that break coherence affect control, and how RMC and the physical residuals keep the forecast coherent (Sections~\ref{sec:coherence} and~\ref{sec:ablations}); finally we report closed-loop success in simulation and on a real robot (Sections~\ref{sec:closed_loop} and~\ref{sec:realworld}).

\subsection{Experimental Setup}
\label{sec:setup}
We evaluate on LIBERO Spatial, Object, Goal and Long~\citep{liu2023libero} and on ManiSkill3 PushCube, PickCube and StackCube~\citep{taomaniskill3}, following~\citep{lin2026roboflow4d}. On the real robot, we train the DP~\citep{chi2024diffusion} and DiT~\citep{hou2025dita}.
For the 4D world model comparison, we train RoboFlow4D and evaluate on the same held-out anchors.

\subsection{Accuracy of Goal Flow Prediction}
\label{sec:forecast_rf4d}
\begin{figure*}[t]
\centering
\definecolor{grpgrip}{HTML}{19C6E6}\definecolor{grpobj}{HTML}{D55E00}
\begin{minipage}{\linewidth}
\begin{minipage}[t]{0.32\linewidth}\centering\footnotesize Gripper points (as RoboFlow4D)\\[2pt]\tikz\node[draw=grpgrey,line width=0.9pt,dashed,rounded corners=3pt,inner sep=1.2pt]{\includegraphics[width=0.94\linewidth]{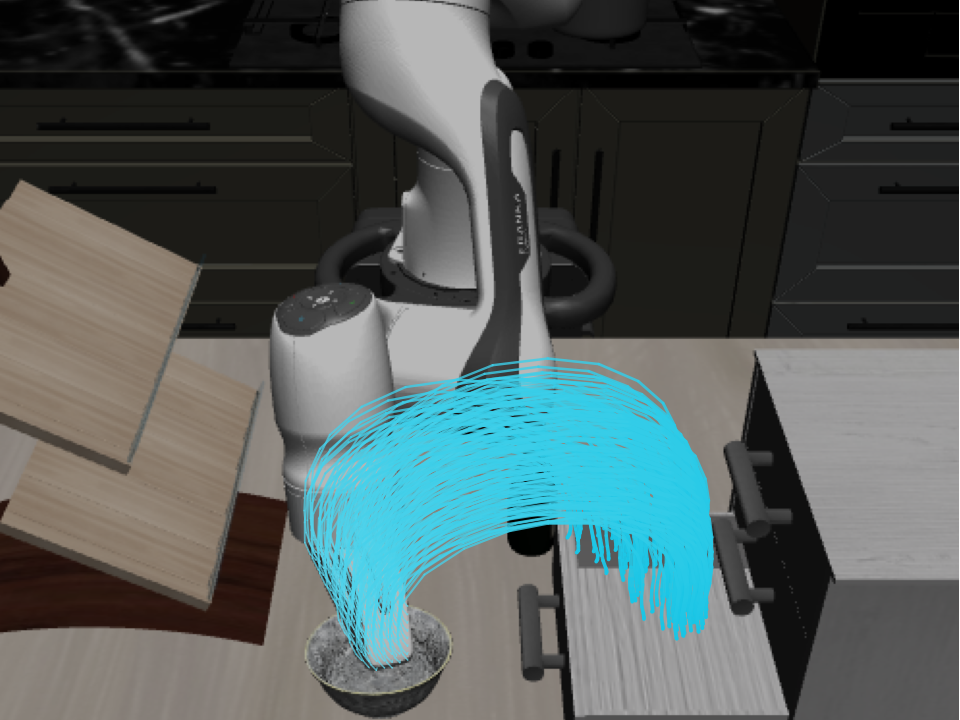}};\end{minipage}\hfill
\begin{minipage}[t]{0.32\linewidth}\centering\footnotesize Gripper and arm\\[2pt]\tikz\node[draw=grpred,line width=0.9pt,rounded corners=3pt,inner sep=1.2pt]{\includegraphics[width=0.94\linewidth]{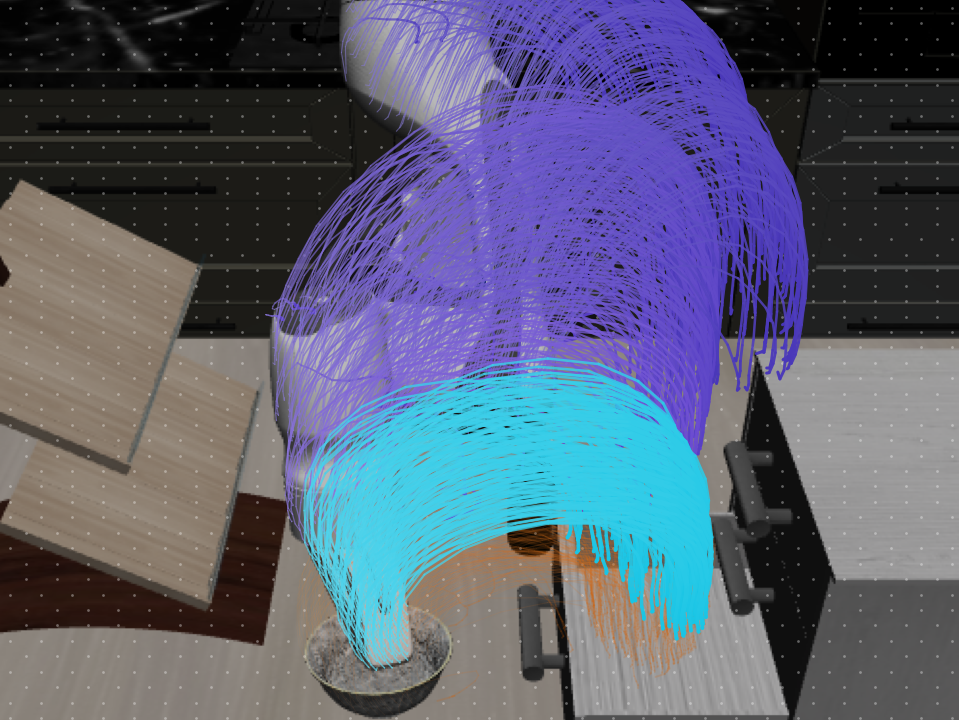}};\end{minipage}\hfill
\begin{minipage}[t]{0.32\linewidth}\centering\footnotesize Manipulated object\\[2pt]\tikz\node[draw=grpred,line width=0.9pt,rounded corners=3pt,inner sep=1.2pt]{\includegraphics[width=0.94\linewidth]{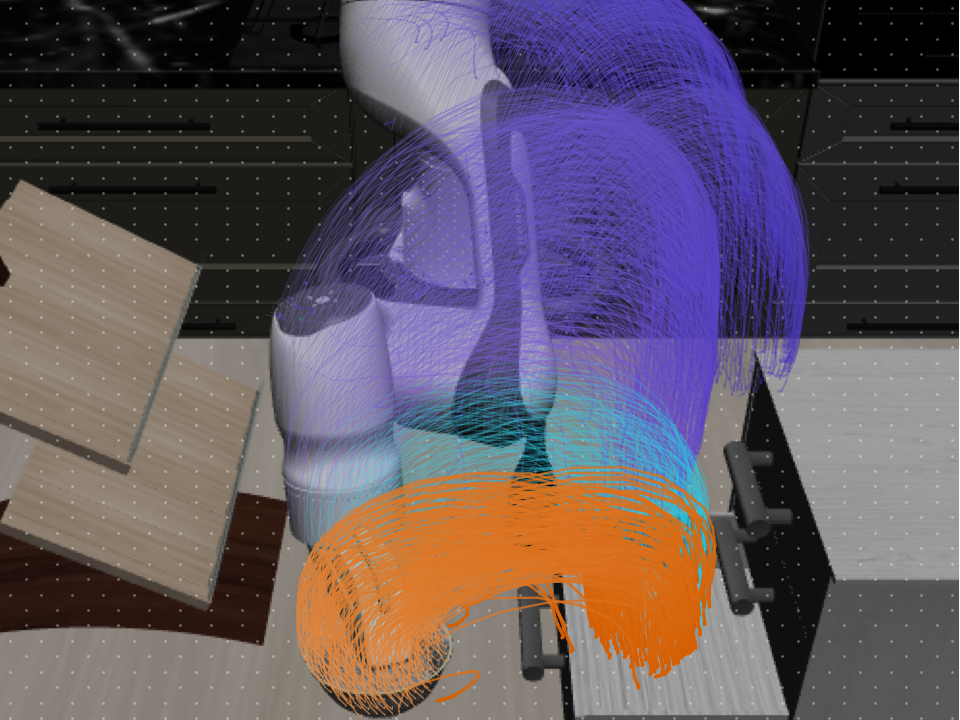}};\end{minipage}
\end{minipage}\\[1pt]
{\footnotesize\emph{LIBERO: put the black bowl in the bottom drawer of the cabinet and close it}}
\caption{\textbf{RoboWorld4D goal flows by point group, compared with gripper points only.} Goal-mode forecasts to the end of the current stage at one decision of a closed-loop LIBERO-Long episode. Left: only the gripper points, the kind of set that RoboFlow4D forecasts. Middle, right: the same forecast queried on a regular grid over every pixel (dots: static), highlighting the \textcolor{grpgrip}{gripper} and the arm, or the \textcolor{grpobj}{bowl}, which the forecast carries into the drawer. Track colors deepen towards the stage end.}\label{fig:groups_main}
\end{figure*}

On 2062 held-out LIBERO anchors, the stage-end gripper error is 4.95\,cm for \method\ and 11.40\,cm for RoboFlow4D; on 542 StackCube anchors, it is 3.88\,cm against 10.88\,cm, and \method\ has the smaller error on 91.8\% and 90.4\% of the anchors. To separate the backbone from the rest of the model, we swap in RoboFlow4D's flow backbone with the same LIBERO-Long fine-tuning: its gripper-point error is 5.74\,cm, against 2.56\,cm for \method.
Figure~\ref{fig:groups_main} contrasts the 100 gripper points that RoboFlow4D forecasts with the queries that \method\ can answer anywhere in the image.

\begin{figure}[t]
\centering
\includegraphics[width=\linewidth]{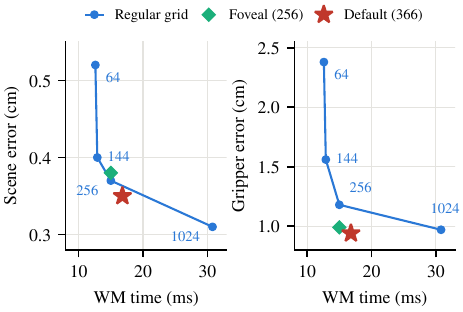}
\caption{\textbf{Query layout at deployment.} Future 3D prediction error on LIBERO-Spatial. Left: whole-scene error; right: gripper error.}\label{fig:query_cost}
\end{figure}

The forecast is also much cheaper.
On the same RTX 5090, RoboFlow4D's flow model takes 509\,ms to forecast 100 points over 20 future frames with 20 DDIM steps, while \method\ forecasts 366 points in 25.6\,ms.
Part of this difference comes from the backbone and part from how the output is produced.
To isolate the second part, we replace the single-pass output head of \method\ with a diffusion head on the same backbone: one forecast of 366 points with 20 DDIM steps then takes 303\,ms, an order of magnitude longer.
The cost of a forecast follows the number of queries, since the scene is encoded once (Figure~\ref{fig:query_cost}): from 64 to 1024 grid queries the WM time grows from 12.6 to 30.8\,ms, and at equal cost, placing 256 queries foveally around the gripper lowers the gripper error from 1.18 to 0.99\,cm; the default 366-point layout gives the lowest gripper error, 0.94\,cm, at 16.8\,ms on an RTX PRO 6000.

\begin{table}[t]
\centering\small
\newcommand{\hb}{\cellcolor{blue!20}}\newcommand{\hs}{\cellcolor{blue!8}}
\caption{\textbf{ManiSkill3 Benchmark (\%).} 100 demonstrations per task, 300-step limit, 100 evaluation episodes for PushCube and PickCube and 900 for StackCube. Reference rows are taken from RoboFlow4D; $^\dagger$trained with 1000 demonstrations and evaluated over 125 rollouts, as reported by PhysGen~\citep{song2026physgen}. {\setlength{\fboxsep}{1pt}\protect\colorbox{blue!20}{Best} and \protect\colorbox{blue!8}{second best} per column; RoboWorld4D in bold.}}\label{tab:maniskill_benchmark}
\setlength{\tabcolsep}{3pt}
\resizebox{\linewidth}{!}{%
\begin{tabular}{lrrrrr}
\toprule
Method & Push & Pick & Stack & Avg. & Params (B)\\
\midrule
BC~\citep{mandlekar2021robomimic} & 26.0 & 1.0 & 0.0 & 9.0 & $\sim$0.001\\
ACT~\citep{zhao2023act} & 30.0 & 2.0 & 1.0 & 11.0 & $\sim$0.02\\
RDT$^\dagger$~\citep{liu2025rdt} & \hb 100.0 & \hs 77.0 & \hb 74.0 & \hs 83.7 & 1.2\\
$\pi_0$$^\dagger$~\citep{black2025pi0} & \hb 100.0 & 60.0 & 48.0 & 69.3 & 3.3\\
OpenVLA~\citep{kim2024openvla} & 10.0 & 0.0 & 2.0 & 4.0 & 7.54\\
\midrule
DP~\citep{chi2024diffusion} & 31.0 & 3.0 & 3.0 & 12.3 & 0.12\\
\quad w/ RoboFlow4D~\citep{lin2026roboflow4d} & 41.0 & 13.0 & 12.0 & 22.0 & 0.91\\
\quad \textbf{w/ RoboWorld4D} & \hb\textbf{100.0} & \hb\textbf{97.0} & \textbf{45.2} & \textbf{80.7} & \textbf{0.39}\\
\midrule
DiT~\citep{lin2026roboflow4d} & 32.0 & 4.0 & 2.0 & 12.7 & 0.33\\
\quad w/ RoboFlow4D~\citep{lin2026roboflow4d} & 45.0 & 14.0 & 12.0 & 23.7 & 1.12\\
\quad \textbf{w/ RoboWorld4D} & \hs\textbf{99.0} & \hb\textbf{97.0} & \hs\textbf{65.6} & \hb\textbf{87.2} & \textbf{0.40}\\
\bottomrule
\end{tabular}}
\end{table}
\begin{figure}[t]
\centering
\includegraphics[width=\linewidth]{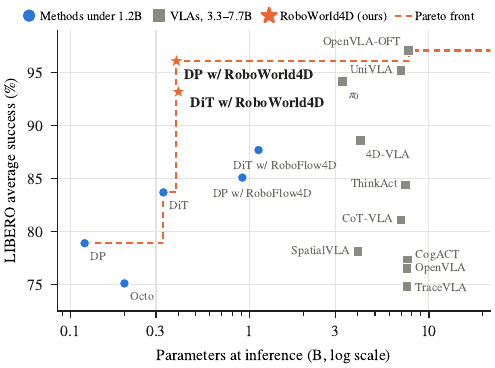}
\caption{\textbf{LIBERO success versus parameters run at inference} (average over the four suites; values from Tables~\ref{tab:libero_benchmark} and~\ref{tab:libero_published}). The dashed line is the Pareto front: no plotted method with fewer parameters scores higher.}\label{fig:libero_pareto}
\end{figure}

\subsection{Coherence of Forecast Errors}
\label{sec:coherence}
\begin{figure*}[t]
\centering
\begin{minipage}[t]{0.485\textwidth}\centering
\includegraphics[width=\linewidth]{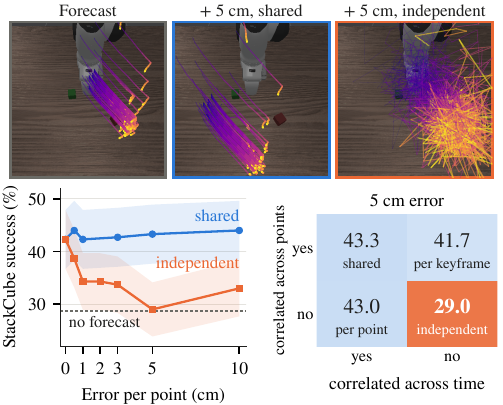}
\caption{\textbf{Correlation of Goal-flow Error and Success Rate.} Top: the predicted goal flow and the same flow with 5\,cm errors, shared or independent. Bottom: success of the DP policy as the error grows (left; shaded bands: 95\% binomial confidence intervals over 300 episodes) and at 5\,cm for the four correlation structures (right); track colors run from purple (now) to yellow (stage end).}\label{fig:coherence}
\end{minipage}\hfill
\begin{minipage}[t]{0.485\textwidth}\centering
\includegraphics[width=\linewidth]{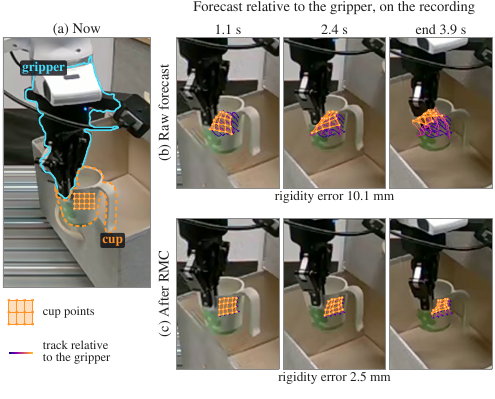}
\caption{\textbf{RMC holds a grasped cup together.} (a) A held-out FR3 decision (Cup into drawer), with a $5{\times}4$ patch of query points on the cup. (b, c) Their forecast relative to the gripper, drawn on the recorded frames with the recorded gripper motion: the raw $\widetilde{\vx}$ shears, folds and slides the patch; after RMC, without object labels, $\widehat{\vx}$ keeps it in shape and in place. Rigidity error: mean absolute change of pairwise distances (zero if rigid).}\label{fig:rmc}
\end{minipage}
\vspace{-10pt}
\end{figure*}

We perturb the predicted goal flow before the policy reads it, keeping the world model, the policy and the evaluation episodes fixed.
We study policies whose success depends on the forecast: removing the goal flow lowers StackCube success of the DP policy from 45.2 to 28.7\% and LIBERO-Long success of the DiT policy from 85.0\% to about one quarter.
Each perturbation adds Gaussian offsets with the same per-point standard deviation but a different correlation: independent for every point and keyframe, one offset shared by all points and keyframes, one fixed offset per point, or one offset per keyframe shared by all points.
The standard deviation spans 0.5--10\,cm, around the 1--5\,cm errors of \method\ itself. Figure~\ref{fig:coherence} shows the result on StackCube over 300 paired episodes.
Independent errors lower success from 42.3\% to 34.3\% at 1\,cm and to 29.0\% at 5\,cm, the level without a forecast, while one shared offset of the same size leaves it at 42.3--44.0\% up to 10\,cm.
Errors that are correlated only across time (one offset per point) or only across points (one offset per keyframe) are also tolerated, with 43.0 and 41.7\% at 5\,cm (Figure~\ref{fig:coherence}, right).
The pattern holds for two further training seeds, for the DiT policy and on LIBERO-Long (Table~\ref{tab:generality}): at 5\,cm, independent errors give 24.1, 33.0, 7.0 and 2.5\%, while shared offsets give 43.0, 40.7, 68.7 and 84.5\%, close to the unperturbed 45.2, 42.8, 65.6 and 85.0\%.
The policy therefore reads how points move together rather than where each point lies.

RMC is built for this kind of coherence. Without object labels, it learns that a grasped cup moves with the gripper that holds it (Figure~\ref{fig:rigid_embedding_real}) and pulls the cup's points toward one shared rigid motion (Figure~\ref{fig:rmc}); in the same forward pass, the rigidity error of a patch of points on the cup falls from 10.1\,mm before RMC to 2.5\,mm after it.
Two otherwise identical fine-tunings of the world model, with and without RMC, have nearly the same per-point error (less than 1\,mm apart), but without RMC the pairwise rigidity error between points of the same body nearly doubles, from 5.6 to 10.0\,mm on StackCube and from 5.1 to 9.2\,mm over all ManiSkill3 validation tasks, worse in every evaluated episode; in the final world model, the learned gate reaches 0.72.

\begin{table}[t]
\centering\small
\newcommand{\hb}{\cellcolor{blue!20}}\newcommand{\hs}{\cellcolor{blue!8}}
\caption{\textbf{Coherence across seeds, tasks and policies} (success, \%). No added error against goal-flow errors of 5\,cm per point, one offset shared by all points or drawn independently per point and keyframe; each row on the same episodes. {\setlength{\fboxsep}{1pt}\protect\colorbox{blue!20}{Best} and \protect\colorbox{blue!8}{second best} per row.}}\label{tab:generality}
\setlength{\tabcolsep}{4pt}
\begin{tabular}{llccc}
\toprule
Task & Policy & None & Shared & Indep.\\
\midrule
StackCube & DP, seed 0 & \hs 42.3 & \hb 43.3 & 29.0\\
StackCube & DP, seed 1 & \hb 45.2 & \hs 43.0 & 24.1\\
StackCube & DP, seed 2 & \hb 42.8 & \hs 40.7 & 33.0\\
StackCube & DiT & \hs 65.6 & \hb 68.7 & 7.0\\
LIBERO-Long & DiT & \hb 85.0 & \hs 84.5 & 2.5\\
\bottomrule
\end{tabular}
\end{table}

\subsection{Ablation Studies}
\label{sec:ablations}
Table~\ref{tab:scratch_ablations} retrains a one-second variant of the world model from scratch with each physical term switched off: every term lowers the prediction error on all six suites, and RMC matters most, raising the error by 23.1\% on average when removed.
In the final world model, removing RMC leaves the per-point error nearly unchanged but nearly doubles the rigidity error between points of the same body (Section~\ref{sec:coherence}).
Removing the executed action history, the robot state or the language raises the gripper forecast error on held-out StackCube windows by 5.4, 3.9 and 1.6\,mm, and removing the goal flow altogether lowers StackCube success of the DP policy from 45.2 to 28.7\%.

\begin{table}[t]
\centering\footnotesize
\caption{\textbf{Physical terms retrained from scratch.} A one-second variant of the world model, pretrained on LIBERO and ManiSkill3 together; each term is switched off on its own and the model retrained with the same data and schedule. Increase of the one-second prediction error over the full model (\%), 100 held-out windows per suite (L-90: LIBERO-90; MS3: ManiSkill3). {\setlength{\fboxsep}{1pt}\protect\colorbox{blue!20}{Largest} and \protect\colorbox{blue!8}{second largest} increase per column.}}\label{tab:scratch_ablations}
\setlength{\tabcolsep}{2.3pt}
\begin{tabular}{lccccccc}
\toprule
 & \multicolumn{7}{c}{Prediction error increase (\%)}\\
\cmidrule(lr){2-8}
Term off & Long & Goal & Object & Spatial & L-90 & MS3 & Mean\\
\midrule
RMC & \cellcolor{blue!20}$+$21.5 & \cellcolor{blue!20}$+$21.2 & \cellcolor{blue!8}$+$30.1 & \cellcolor{blue!20}$+$23.6 & \cellcolor{blue!20}$+$24.1 & \cellcolor{blue!20}$+$18.0 & \cellcolor{blue!20}$+$23.1\\
Non-penetration & \cellcolor{blue!8}$+$19.7 & \cellcolor{blue!8}$+$19.5 & \cellcolor{blue!20}$+$31.9 & \cellcolor{blue!8}$+$18.6 & \cellcolor{blue!8}$+$23.7 & \cellcolor{blue!8}$+$14.4 & \cellcolor{blue!8}$+$21.3\\
Acceleration & $+$12.5 & $+$16.6 & $+$21.6 & $+$17.4 & $+$14.0 & $+$8.6 & $+$15.1\\
\bottomrule
\end{tabular}
\end{table}
\begin{figure*}[t]
\centering
\definecolor{flowarmA}{HTML}{2F3FA8}\definecolor{flowarmB}{HTML}{9A7BE6}\definecolor{flowgrip}{HTML}{19C6E6}\definecolor{flowobj}{HTML}{D55E00}
\setlength{\tabcolsep}{0.5pt}
\begin{tabular}{@{}cccc@{}}
\includegraphics[width=0.246\linewidth]{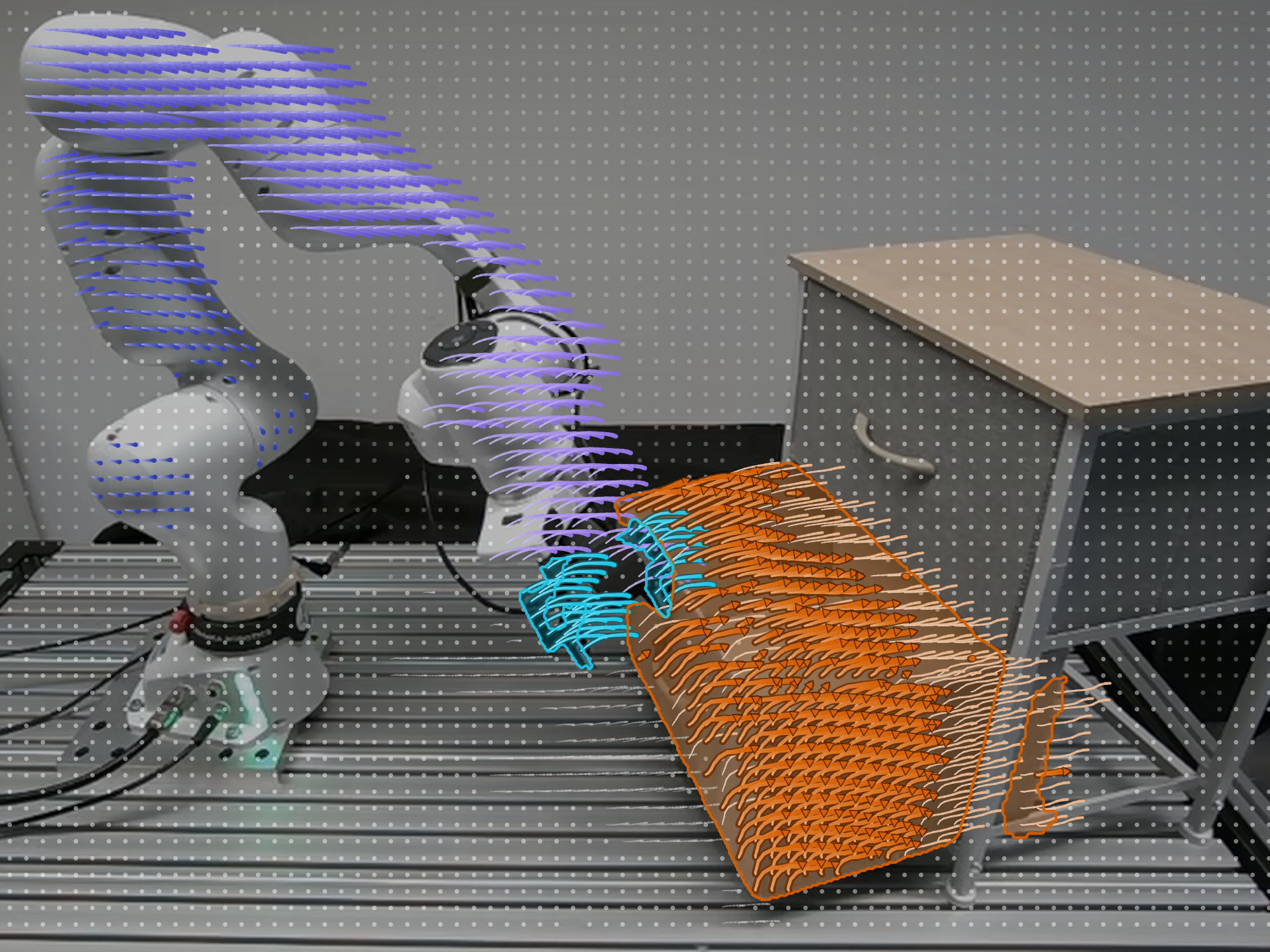} &
\includegraphics[width=0.246\linewidth]{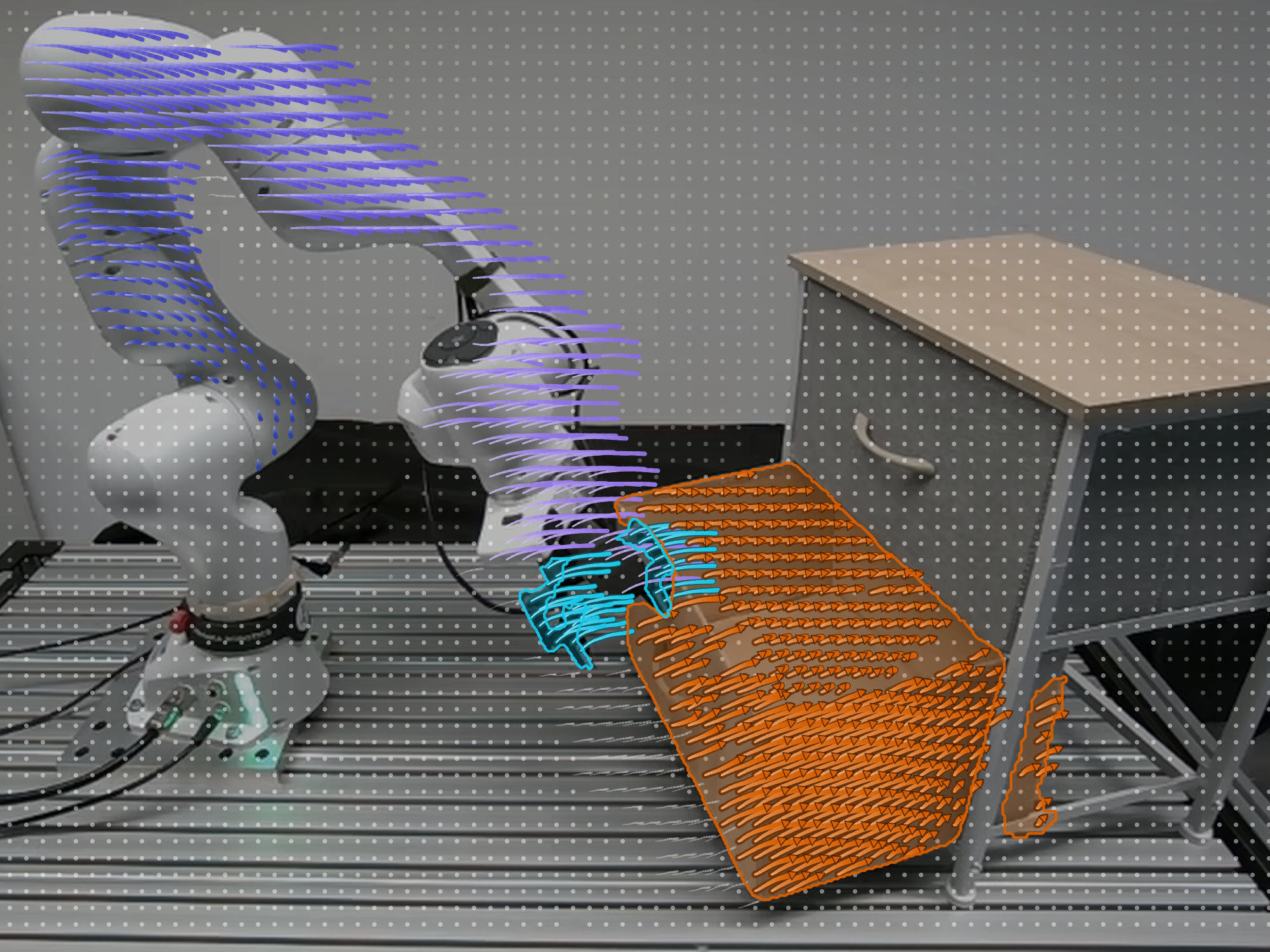} &
\includegraphics[width=0.246\linewidth]{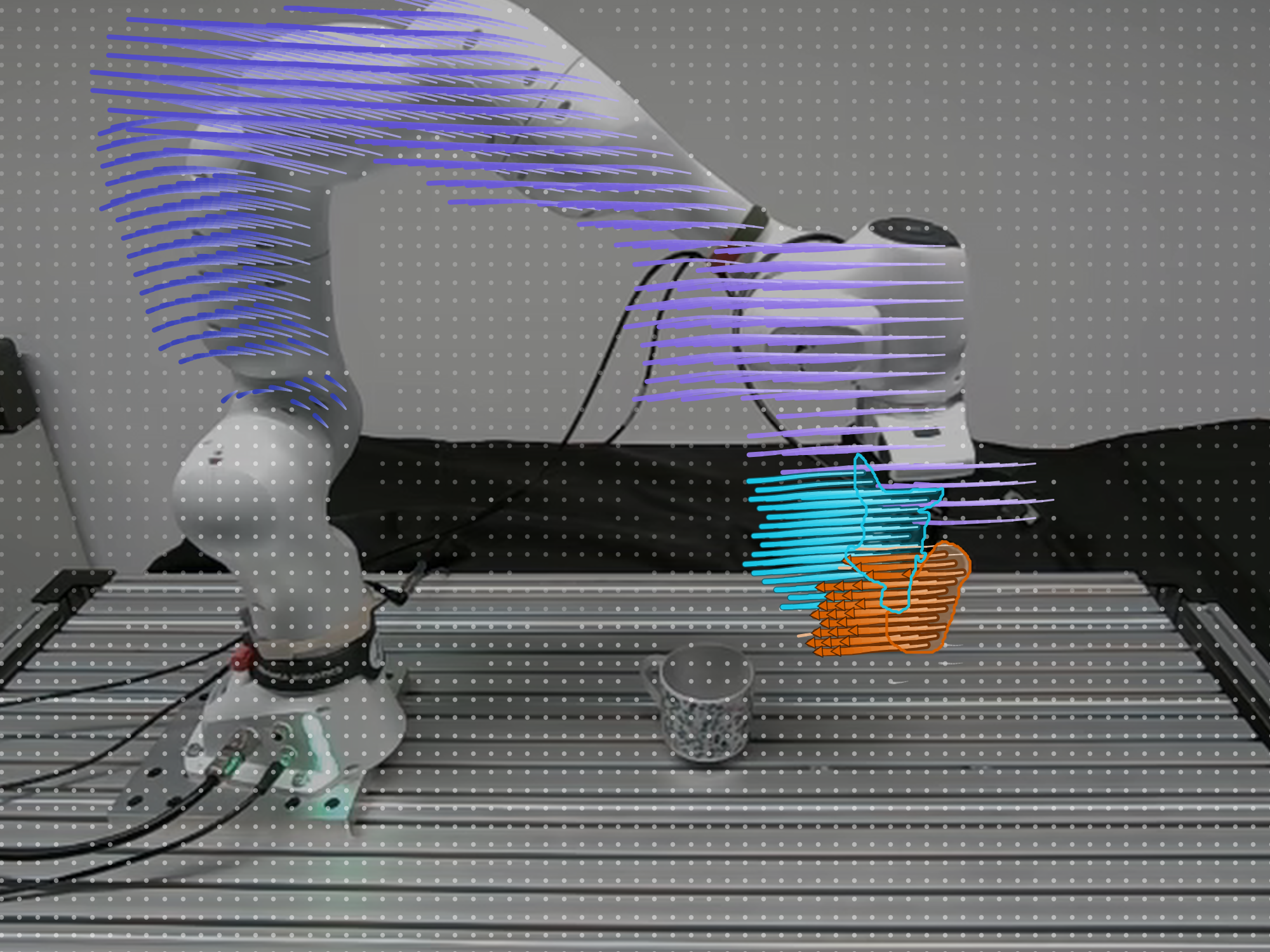} &
\includegraphics[width=0.246\linewidth]{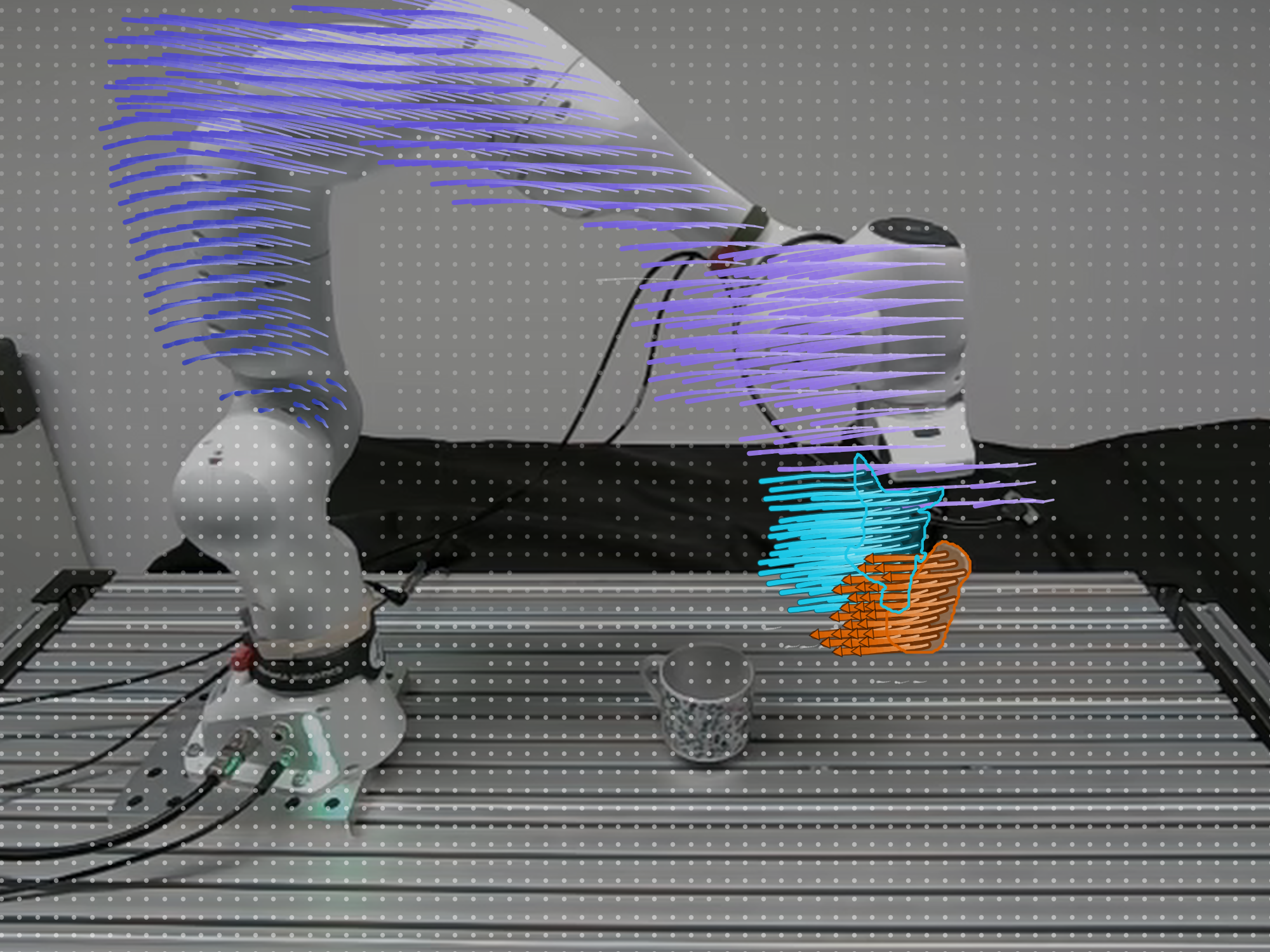}\\
\multicolumn{2}{c}{\footnotesize reference \quad|\quad prediction: \emph{close the bottom drawer of the cabinet}} &
\multicolumn{2}{c}{\footnotesize reference \quad|\quad prediction: \emph{put the brown cup into the blue mug}}
\end{tabular}
\caption{\textbf{Global Motion Prediction on Franka Robot Arm.} One-second forecasts from held-out frames, queried on a regular grid over all pixels with valid depth. Reference tracks come from forward kinematics on the robot and from CoTracker with calibrated D455 depth elsewhere. Colors: arm from \textcolor{flowarmA}{shoulder} to \textcolor{flowarmB}{wrist}, \textcolor{flowgrip}{gripper} and \textcolor{flowobj}{manipulated object}; white dots are static points and grey strokes other moving points; tracks fade to $+1$\,s. Thin pale-orange tracks in the reference panels are object points without a usable tracker track, moved by the measured rigid motion of the object. Shading and outlines mark the gripper and the object in the current frame.}
\label{fig:realworld}
\end{figure*}
\begin{table*}[t]
\centering\small
\newcommand{\na}{\textcolor{black!35}{--}}
\caption{\textbf{Real-world success rate (\%) and run time (s) on the Franka.} Ten trials per task with the same object placements for all methods; all methods are trained on the same demonstrations. Time is averaged over successful trials (--: no success). The DiT baseline is Dita~\citep{hou2025dita} trained with its official recipe; our DiT policy uses the same style of denoiser (Section~\ref{sec:policy}). Best in \textbf{bold}, second best \underline{underlined}.}\label{tab:realworld}
\setlength{\tabcolsep}{4.5pt}
\begin{tabular}{lcccccccccc}
\toprule
 & \multicolumn{2}{c}{Pick-and-place} & \multicolumn{2}{c}{Cup insertion} & \multicolumn{2}{c}{Cup into drawer} & \multicolumn{2}{c}{Close drawer} & \multicolumn{2}{c}{Avg.}\\
\cmidrule(lr){2-3}\cmidrule(lr){4-5}\cmidrule(lr){6-7}\cmidrule(lr){8-9}\cmidrule(lr){10-11}
Method & Succ.\,$\uparrow$ & Time\,$\downarrow$ & Succ.\,$\uparrow$ & Time\,$\downarrow$ & Succ.\,$\uparrow$ & Time\,$\downarrow$ & Succ.\,$\uparrow$ & Time\,$\downarrow$ & Succ.\,$\uparrow$ & Time\,$\downarrow$\\
\midrule
DP~\citep{chi2024diffusion} & 0 & \na & \underline{10} & \textbf{29.1} & 20 & 41.6 & 60 & \textbf{18.6} & 22.5 & \textbf{24.9}\\
\quad w/ RoboFlow4D~\citep{lin2026roboflow4d} & \underline{10} & 64.8 & 0 & \na & 0 & \na & 30 & 33.0 & 10.0 & 41.0\\
\quad w/ RoboWorld4D (ours) & \textbf{30} & \textbf{28.2} & \textbf{30} & 44.8 & \underline{50} & \textbf{32.3} & \underline{90} & 30.4 & \textbf{50.0} & 32.7\\
\midrule
DiT~\citep{hou2025dita} & 0 & \na & \underline{10} & 89.1 & 10 & 105.7 & 30 & 64.3 & 12.5 & 77.5\\
\quad w/ RoboFlow4D~\citep{lin2026roboflow4d} & 0 & \na & 0 & \na & 0 & \na & 70 & 47.0 & 17.5 & 47.0\\
\quad w/ RoboWorld4D (ours) & \underline{10} & \underline{36.2} & \underline{10} & \underline{37.0} & \textbf{60} & \underline{35.9} & \textbf{100} & \underline{22.0} & \underline{45.0} & \underline{28.3}\\
\bottomrule
\end{tabular}
\end{table*}
\subsection{Closed-Loop Experiments}
\label{sec:closed_loop}
\label{sec:policy_results}
Table~\ref{tab:libero_benchmark} reports LIBERO success.
With the full world model and the DP denoiser, \method\ reaches 96.6\%, 98.8\%, 97.8\% and 91.0\% on Spatial, Object, Goal and Long, above DP + RoboFlow4D on every suite.
With the DiT denoiser it reaches 94.8\%, 98.6\%, 94.2\% and 85.0\% (average 93.2\%, 0.40B parameters), above DiT + RoboFlow4D on every suite.
The DP average of 96.1\% with 0.39B parameters is also higher than that of published robot-pretrained policies such as $\pi_0$ (94.2\%, 3.3B)~\citep{black2025pi0,kim2025openvlaoft}, whose inputs and training protocols differ (Appendix~\ref{sec:supp_baselines}).
In the success--parameter plane of Figure~\ref{fig:libero_pareto}, which also includes OpenVLA-OFT from Table~\ref{tab:libero_published}, \method\ lies on the Pareto front: no plotted method with fewer parameters reaches a higher average, and OpenVLA-OFT, the only plotted one above it, uses 20 times as many parameters.

On ManiSkill3 (Table~\ref{tab:maniskill_benchmark}), \method\ reaches 80.7 and 87.2\% on average with the DP and DiT, against 22.0 and 23.7\% for RoboFlow4D. With 100 demonstrations per task, the DiT policy also exceeds the averages that $\pi_0$ and RDT reach with 1000 demonstrations (69.3 and 83.7\%), although RDT is better on StackCube.

\subsection{Real-World Experiments}
\label{sec:realworld}

A Franka FR3 with an agent-view D455 RGB-D camera and a D405 wrist camera records 320 demonstrations of four tasks at 10\,Hz. One real-world WM, shared across the four tasks, is evaluated here in its fixed-horizon mode (Section~\ref{sec:formulation}): from four RGB history frames and the $M=10$ actions about to be executed, it predicts the next second. Over 142 held-out windows from 12 of the 16 held-out episodes, reconstruction and prediction errors over the next second are 0.64 and 1.72\,cm over all points and 1.46 and 2.20\,cm over all gripper pixels, against 1.83 and 4.25\,cm prediction error for a zero-motion forecast. Up to the end of the stage, the gripper error is 4.44\,cm, against 14.67\,cm for zero motion.
Figure~\ref{fig:realworld} pairs reference tracks with predictions.

Table~\ref{tab:realworld} compares policies on the FR3.
With \method, the DP policy succeeds in 20 of 40 trials, and the DiT policy in 18, compared with 9 for the official Diffusion Policy, 5 for the DiT baseline, and 4 and 7 for their RoboFlow4D variants. In total, it takes about 107 and 123\,ms with the DP and DiT policies, compared to 767 and 1144\,ms with RoboFlow4D on an RTX 5090.

\begin{table}[t]
\centering\small
\newcommand{\hb}{\cellcolor{blue!20}}\newcommand{\hs}{\cellcolor{blue!8}}
\caption{\textbf{LIBERO Benchmark (\%).} Params: all parameters run at inference, frozen encoders included. {\setlength{\fboxsep}{1pt}\protect\colorbox{blue!20}{Best} and \protect\colorbox{blue!8}{second best} per column; RoboWorld4D in bold.}}\label{tab:libero_benchmark}
\setlength{\tabcolsep}{3pt}
\resizebox{\linewidth}{!}{%
\begin{tabular}{lrrrrrr}
\toprule
Method & Spatial & Object & Goal & Long & Avg. & Params (B)\\
\midrule
Octo~\citep{octo2024} & 78.9 & 85.7 & 84.6 & 51.1 & 75.1 & $\sim$0.20\\
$\pi_0$~\citep{black2025pi0} & \hb 96.8 & \hb 98.8 & \hs 95.8 & 85.2 & 94.2 & 3.3\\
SpatialVLA~\citep{qu2025spatialvla} & 88.2 & 89.9 & 78.6 & 55.5 & 78.1 & 4.03\\
4D-VLA~\citep{zhang2025fourdvla} & 88.9 & 95.2 & 90.9 & 79.1 & 88.6 & $\sim$4.15\\
CoT-VLA~\citep{zhao2025cotvla} & 87.5 & 91.6 & 87.6 & 69.0 & 81.1 & 7.0\\
UniVLA~\citep{bu2025univla} & 96.5 & 96.8 & 95.6 & \hb 92.0 & \hs 95.2 & $\sim$7\\
ThinkAct~\citep{huang2025thinkact} & 88.3 & 91.4 & 87.1 & 70.9 & 84.4 & 7.4\\
OpenVLA~\citep{kim2024openvla} & 84.7 & 88.4 & 79.2 & 53.7 & 76.5 & 7.54\\
TraceVLA~\citep{zheng2024tracevla} & 84.6 & 85.2 & 75.1 & 54.1 & 74.8 & 7.54\\
CogACT~\citep{li2024cogact} & 87.5 & 90.2 & 78.4 & 53.2 & 77.3 & 7.6\\
\midrule
DP~\citep{chi2024diffusion} & 81.6 & 91.5 & 78.4 & 64.0 & 78.9 & 0.12\\
\quad w/ RoboFlow4D~\citep{lin2026roboflow4d} & 89.8 & 93.2 & 85.2 & 72.0 & 85.1 & 0.91\\
\quad \textbf{w/ RoboWorld4D} & \hs\textbf{96.6} & \hb\textbf{98.8} & \hb\textbf{97.8} & \hs\textbf{91.0} & \hb\textbf{96.1} & \textbf{0.39}\\
\midrule
DiT~\citep{lin2026roboflow4d} & 84.2 & 96.3 & 85.4 & 68.8 & 83.7 & 0.33\\
\quad w/ RoboFlow4D~\citep{lin2026roboflow4d} & 90.2 & 97.0 & 88.4 & 75.2 & 87.7 & 1.12\\
\quad \textbf{w/ RoboWorld4D} & \textbf{94.8} & \hs\textbf{98.6} & \textbf{94.2} & \textbf{85.0} & \textbf{93.2} & \textbf{0.40}\\
\bottomrule
\vspace{8pt}
\end{tabular}}
\end{table}

\section{Conclusions and Limitations}
\label{sec:analysis}
We presented \method, a query-centric 4D world model that encodes visual history, executed actions and the instruction once and decodes metric 3D trajectories at arbitrary space-time queries in a single pass.
Rigid Motion Coupling learns which points move together without object masks and, together with gripper non-penetration and acceleration residuals, promotes physically coherent forecasts.
As with methods based on local rigidity, articulated or deformable bodies are approximated piecewise, while the deterministic forecast represents one future per query; our diffusion-head variant incurs an order-of-magnitude slowdown.
Simulation filters occluded gripper points using depth; real-world evaluation uses kinematic and tracked references, with ten trials per task indicating success trends.
Controlled perturbations show that policies following the forecast are more sensitive to incoherent errors than equally large shared offsets; removing RMC or either physical residual degrades forecasting on every suite.
The resulting goal flow guides a diffusion policy in closed loop, refreshed after every executed action chunk.
\method\ forecasts more accurately than RoboFlow4D in about a twentieth of the time, is competitive with much larger vision-language-action models on LIBERO, and more than doubles the real-robot success of the official Diffusion Policy baseline.
Together, these results pave the way for robots that anticipate how interacting bodies move and turn coherent scene predictions into effective action in real time.

\section*{LLM Usage Statement}
The research ideas, the method and the experimental design are the authors' own.
We used Claude (Anthropic) as a coding assistant to implement and debug parts of the training, evaluation and deployment code, to automate experiment runs on our servers, and to write the scripts that compute the metrics and draw the plots.
We also used it to edit the wording of the manuscript.
Gemini (Google) was used to check the status of running training jobs.
We checked every reported result and reference against the cited paper.

\label{mainbodyend}
{\small
\bibliographystyle{ieeenat_fullname}
\bibliography{main}
}
\clearpage
\appendix
\section{World Model Details}
\label{sec:supp_full_model}
The full world model has 240M parameters, of which 124M are trained: a frozen 192-dimensional ViT-Tiny image encoder (5.5M), a frozen SigLIP text tower (110M) with a trainable projection, two scene/action fusion layers, and ten 768-dimensional decoder layers with 12 heads; every decoder layer applies cross-attention to the scene tokens and an MLP to each query independently.
In RMC, the weighted Kabsch registration of each query sums over all queries of the same scene sample without a spatial radius, so points far apart in the image can support one registration and no object partition is imposed.
Joint pretraining concatenates the training windows of LIBERO Spatial/Object/Goal/Long/90 and ManiSkill3 and samples them uniformly, so each dataset contributes in proportion to its number of windows; no per-dataset sampling weights are applied.
Both simulators use normalized end-effector increments, but one action unit corresponds to 0.05\,m and 0.5\,rad in LIBERO and to 0.1\,m and 0.1\,rad in ManiSkill3.
Before joint training we express all actions in LIBERO units, multiplying ManiSkill3 translations by 2 and rotations by 0.2; the gripper command is unchanged.

\paragraph{Evaluation.}
For the comparisons in Table~\ref{tab:scratch_ablations} and Figure~\ref{fig:query_cost}, each suite is evaluated on 100 held-out windows spread over its validation episodes; a window is identified by its episode and anchor frame, and all compared models are evaluated on exactly the same windows.
Train/validation splits are per demonstration and fixed in advance.
Querying target times at or before the current frame gives a 4D reconstruction of the observed motion, and times after it give the forecast; reconstruction and prediction errors average the Euclidean position error over the valid target times of each range rather than taking only the final time.

\paragraph{RoboFlow4D backbone control.}
With RoboFlow4D's flow backbone in place of RoboWorld4D's, the gripper-point prediction error on the held-out Long windows is more than twice as large after the same LIBERO-Long fine-tuning, 5.74 against 2.56\,cm (joint pretraining only: 6.09 against 3.02\,cm).
The RoboFlow4D-backbone variant of Section~\ref{sec:forecast_rf4d} adds action-chunk conditioning, fixes the prediction horizon to the length of the action chunk, and applies RMC and the acceleration residual to denoised trajectories.
It predicts 100 gripper points and omits language, learned visibility and gripper non-penetration.
Its adapter and 3D-alignment teacher are ours rather than those of the released training pipeline.

\section{Loss and Numerical Details}
\label{sec:supp_loss}
\paragraph{Uncertainty-normalized residuals (full form).}
We treat each physical residual as a virtual zero observation~\citep{bastek2025physics}.
Stack the relevant positions as $\mX$ and their predicted marginal variances in a diagonal matrix $\Sigma_X$.
First-order propagation gives a diagonal residual variance
\begin{equation}
 D_r=\sg\!\left[\diag\left(J_r\Sigma_XJ_r^\top\right)\right],
 \qquad J_r=\frac{\partial\vr}{\partial\mX}.
 \label{eq:propagation}
\end{equation}
Here $\diag$ retains the diagonal entries as a diagonal matrix.
Only finite, positive-variance components contribute to
\begin{equation}
 \mathcal{L}_{\mathrm{phys}}=\sum_{r\in\{\mathrm{grip,acc}\}}
 \E\!\left[\tfrac12\vr^\top D_r^{-1}\vr\right].
 \label{eq:physloss}
\end{equation}
The log-determinant term is omitted because $D_r$ is detached and that term contributes no gradient.

\paragraph{Gripper non-penetration.}
Known gripper collision geometry defines convex bodies $\mathcal{C}_{c,\tau}$ at each target time.
For a scene point, let $\delta_{c,\tau}(\widehat{\vx})$ denote the maximum outward signed face distance for convex body $c$, negative in its interior.
We use
\begin{equation}
 r_{\mathrm{grip}}=\max_c\operatorname{ReLU}[-\delta_{c,\tau}(\widehat{\vx})].
\end{equation}
The residual penalizes interior points and permits surface contact.
Robot-surface queries are excluded using training labels.
The geometry and target-time link poses supervise this loss; they are not future-state inputs to the world model.

\paragraph{Acceleration.}
For neighboring target times $\tau_{k-1},\tau_k,\tau_{k+1}$ with spacings $\Delta_1,\Delta_2$ in seconds, the acceleration residual is
\begin{equation}
 \vr_{\mathrm{acc}}=\frac{2}{\Delta_1+\Delta_2}
 \left(\frac{\widehat{\vx}_{\tau_{k+1}}-\widehat{\vx}_{\tau_k}}{\Delta_2}
 -\frac{\widehat{\vx}_{\tau_k}-\widehat{\vx}_{\tau_{k-1}}}{\Delta_1}\right).
\end{equation}
This regularizer penalizes jitter and acts as a smoothness prior on the learned motion.

\paragraph{Variance propagation.}
For a point inside a gripper hull, the active face normal determines the penetration Jacobian.
For the acceleration residual, $\vr_{\mathrm{acc}}$ is linear in three positions, so its variance is the sum of their variances multiplied by squared finite-difference coefficients.
All propagated residual variances are detached.
The unconstrained-position variance is also used for the RMC precision weights, with stopped gradients.

At the current time ($\tau=0$), the unconstrained and RMC-refined positions coincide up to numerical precision.
A query with negligible affinity to all other points obtains a registration supported almost only by itself and can fall back toward its unconstrained trajectory.
RMC thus encourages, but does not guarantee, object-level rigidity.
The gate $g$ is an unconstrained learned scalar.

\section{Policy Details}
\label{sec:supp_policy}
The policy minimizes the demonstration-action denoising loss.
Its goal-flow condition is predicted by the frozen world model, either cached offline or computed online; no gradient flows into the world model.
In simulation, gripper queries lie on the gripper: in LIBERO on its forward-kinematics mesh, kept where a simulator ray cast shows them visible, and in ManiSkill3 on pixels whose ray cast first hits a gripper body. Regular-grid queries use neither.
LIBERO policies use RGB, instruction and eight robot-state coordinates (end-effector position, axis-angle rotation and two finger positions).
Robot states are min-max normalized with training-split statistics.
The policy uses two observation steps and ResNet-50 features.
ManiSkill3 policies also receive the task-goal coordinates alongside the robot state and use the \texttt{pd\_ee\_delta\_pose} controller.
Each ManiSkill3 task has 100 training and six validation demonstrations; evaluation episodes start at seed 100000 with a 300-step limit, 100 episodes for PushCube and PickCube and 900 for StackCube (Table~\ref{tab:maniskill_benchmark}).

\section{Fine-Tuning Ablations}
\label{sec:supp_short_ft}
Starting from one parent world model, each variant changes one component and is fine-tuned with the final recipe; errors are measured on held-out StackCube windows (Table~\ref{tab:supp_short_ft}), and Section~\ref{sec:ablations} quotes the first three rows.
The executed action history matters most: removing it raises the moving-point error by 3.4\,mm and the gripper error by 5.4\,mm.
Removing RMC changes the per-point error by less than 1\,mm, while the rigidity error between points of the same body nearly doubles (Section~\ref{sec:coherence}).

\begin{table}[t]
\centering\small
\caption{\textbf{Fine-tuning ablations.} Goal-flow error (mm) on held-out StackCube windows, averaged over the future keyframes; one change per row.}\label{tab:supp_short_ft}
\setlength{\tabcolsep}{6pt}
\begin{tabular}{lcc}
\toprule
Variant & Moving points & Gripper\\
\midrule
Full model & 14.2 & 9.0\\
\midrule
$-$ action history & $+$3.4 & $+$5.4\\
$-$ robot state & $+$1.7 & $+$3.9\\
$-$ language & $+$0.7 & $+$1.6\\
$-$ RMC & $+$0.6 & $+$0.6\\
$-$ acceleration residual & $+$0.4 & $+$0.8\\
$-$ non-penetration residual & $+$0.7 & $+$0.9\\
\bottomrule
\end{tabular}
\end{table}

\section{Baseline Protocols}
\label{sec:supp_baselines}
The real-robot DP baseline~\citep{chi2024diffusion} uses its released CNN workspace, ResNet-18/GroupNorm visual features and a temporal U-Net, with two observations, a 16-step prediction horizon, eight executed actions and 100 DDPM inference steps.
The real-robot DiT baseline is Dita~\citep{hou2025dita}, which uses its RobotTransformerNet with CLIP/Q-Former visual-text tokens, a ten-action future, ten denoising steps and one executed action per decision; a micro-batch of 64 with eight accumulation steps gives 512 samples per optimizer step.
DiT w/ RoboWorld4D instead keeps RoboWorld4D's observation and goal-flow encoders and replaces only the U-Net denoiser with a diffusion transformer.
The baselines we train ourselves, on the real robot (Section~\ref{sec:realworld}), use the RoboWorld4D environment reset and success evaluation; simulation baseline rows are quoted from the cited papers.
Each baseline keeps its own inputs, pretraining, denoising steps and executed prefix.
On the real robot, DP w/ RoboFlow4D is trained with its official code and default recipe on the same data as ours; RoboFlow4D's released code contains no DiT policy, so DiT w/ RoboFlow4D combines the official Dita recipe with the RoboFlow4D flow model.

\paragraph{Published LIBERO results.}
The 96.1\% average of DP w/ RoboWorld4D is second only to OpenVLA-OFT (97.1\%), which uses 20 times as many parameters, and is the highest among methods under 1B parameters; PhysGen leads on Object.
Table~\ref{tab:libero_published} lists published LIBERO results that are not in Table~\ref{tab:libero_benchmark}, including OpenVLA-OFT in Figure~\ref{fig:libero_pareto}.
The published rows differ from ours in camera inputs, robot pretraining, and evaluation seeds; $\pi_0$ and $\pi_0$-FAST also train one policy on all four suites, whereas RoboWorld4D trains one per suite, and WorldVLA is its 512-pixel model without pretraining (arXiv v1).

\begin{table}[t]
\centering\small
\newcommand{\hb}{\cellcolor{blue!20}}\newcommand{\hs}{\cellcolor{blue!8}}
\caption{\textbf{Further published LIBERO results} (success, \%). Values from each method's paper; $^\dagger$from OpenVLA-OFT Table~I~\citep{kim2025openvlaoft}; $^\ddagger$PhysGen's own count, 3.75B with its frozen text encoder and 3D-VAE. Params: parameters run at inference ($\sim$: from component sizes). {\setlength{\fboxsep}{1pt}\protect\colorbox{blue!20}{Best} and \protect\colorbox{blue!8}{second best} per column; RoboWorld4D in bold.}}\label{tab:libero_published}
\setlength{\tabcolsep}{3pt}
\resizebox{\linewidth}{!}{%
\begin{tabular}{lrrrrrr}
\toprule
Method & Spatial & Object & Goal & Long & Avg. & Params (B)\\
\midrule
PhysGen~\citep{song2026physgen} & 91.0 & \hb 99.6 & 93.8 & 78.8 & 90.8 & 0.73$^\ddagger$\\
$\pi_0$-FAST$^\dagger$~\citep{pertsch2025fast} & 96.4 & 96.8 & 88.6 & 60.2 & 85.5 & $\sim$2.9\\
WorldVLA~\citep{cen2025worldvla} & 87.6 & 96.2 & 83.4 & 60.0 & 81.8 & 7.01\\
OpenVLA-OFT~\citep{kim2025openvlaoft} & \hb 97.6 & 98.4 & \hb 97.9 & \hb 94.5 & \hb 97.1 & 7.7\\
\midrule
\textbf{DP w/ RoboWorld4D} & \hs\textbf{96.6} & \hs\textbf{98.8} & \hs\textbf{97.8} & \hs\textbf{91.0} & \hs\textbf{96.1} & \textbf{0.39}\\
\textbf{DiT w/ RoboWorld4D} & \textbf{94.8} & \textbf{98.6} & \textbf{94.2} & \textbf{85.0} & \textbf{93.2} & \textbf{0.40}\\
\bottomrule
\end{tabular}}
\end{table}

\section{Bimanual Manipulation on RoboDojo}
\label{sec:supp_robodojo}
\begin{figure*}[t]
\centering
\includegraphics[width=\linewidth]{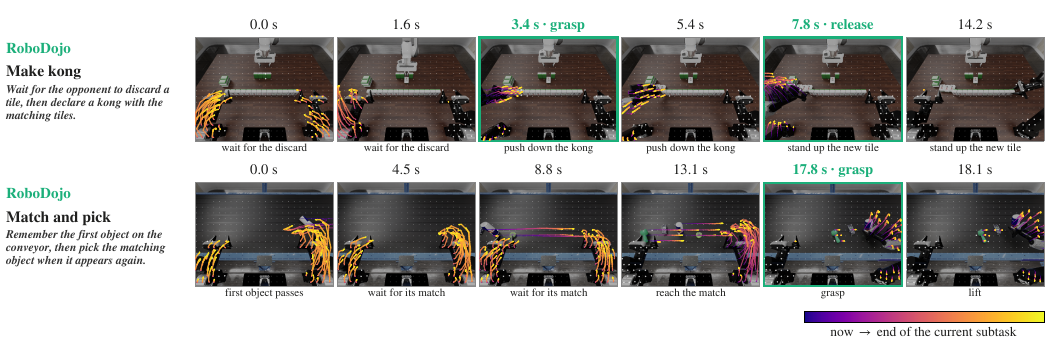}
\caption{\textbf{Goal flows over closed-loop bimanual RoboDojo episodes.}
Rows: the first successful episode of DP w/ RoboWorld4D on Make kong and on Match and pick from conveyor, in the order of the evaluation layouts; head camera, with tracks, colors and drawing rules as in Section~\ref{sec:supp_rollouts} (at most 51 tracks per panel are dropped by the start-point rule).
Green outlines mark the first decision 0.2\,s after a gripper command of either arm switches. In Match and pick the only grasp comes in the last second of the episode, so the first four columns are spaced evenly before it.
Labels below the panels name the subtask being executed.}
\label{fig:supp_rollout_rd}
\end{figure*}

Beyond the single-arm benchmarks, we test RoboWorld4D in a harder setting: four bimanual tasks of the RoboDojo simulation benchmark~\citep{chen2026robodojo} with two ARX X5 arms, Make kong, Match and pick from conveyor, Stack blocks and Classify objects, on which the strongest published policy, $\pi_{0.5}$, averages 16.7\% (Table~\ref{tab:supp_robodojo}).
The strongest published policies, $\pi_0$~\citep{black2025pi0} and $\pi_{0.5}$~\citep{intelligence2025pi05}, are fine-tuned from robot-pretrained foundation checkpoints on 3{,}500 demonstrations of all training tasks, whereas each RoboWorld4D policy is trained only on the 100 demonstrations of its task, with 0.40B parameters against about 3.4B for $\pi_{0.5}$.
Even so, DiT w/ RoboWorld4D reaches 48.7\% on Make kong, against 26.7\% for $\pi_{0.5}$, the best policy in the benchmark paper, and averages 15.3\% over the four tasks, five times the single-task policies (3.0\%) and 1.4 points below $\pi_{0.5}$.
One world model for the four tasks is fine-tuned from the joint LIBERO and ManiSkill3 model on their training demonstrations; robot points are labeled by forward kinematics and all other points by CoTracker3 tracks lifted with depth.
For two arms, each arm's action and state at a step enter the world model as separate tokens through the single-arm projections plus a learned arm embedding, targets are expressed in a base frame centred between the two arm bases, and the gripper points and the gripper non-penetration term cover both grippers; all other weights come from the single-arm model.
The policies predict absolute joint targets for both arms from the head and both wrist cameras and the joint state; each is initialized from the same policy trained without goal flow and then fine-tuned with it (Section~\ref{sec:policy}), with 604 queries: the 366-point layout for each of the two grippers, sharing one 128-point grid.
To make our numbers comparable with the published leaderboard and less dependent on a few lucky layouts, we evaluate the single trained policy of each task with the three official evaluation seeds of RoboDojo, each with its own fixed set of layouts (50, or 25 for Stack blocks), i.e. 150 episodes per task (75 for Stack blocks) (Table~\ref{tab:supp_robodojo}, Figure~\ref{fig:supp_rollout_rd}).

\begin{table}[t]
\centering\small
\newcommand{\hb}{\cellcolor{blue!20}}\newcommand{\hs}{\cellcolor{blue!8}}
\caption{\textbf{Bimanual RoboDojo simulation (success, \%).} Published rows: per-task values of the RoboDojo leaderboard~\citep{chen2026robodojo}. ACT and SmolVLA are trained like RoboWorld4D, on the 100 demonstrations of one task; $\pi_0$ and $\pi_{0.5}$ are fine-tuned from robot-pretrained checkpoints on 3{,}500 demonstrations of all tasks. Ours: one trained policy per task, averaged over the three official evaluation seeds (150 episodes per task, 75 for Stack blocks) for a stable estimate.
Params: all parameters run at inference, in billions ($\sim$: from published component sizes).
{\setlength{\fboxsep}{1pt}\protect\colorbox{blue!20}{Best} and \protect\colorbox{blue!8}{second best} per column; RoboWorld4D in bold.}}\label{tab:supp_robodojo}
\setlength{\tabcolsep}{3pt}
\resizebox{\linewidth}{!}{%
\begin{tabular}{lrrrrrr}
\toprule
Method & Make kong & Match & Stack & Classify & Avg. & Params (B)\\
\midrule
ACT~\citep{zhao2023act} & 7.3 & 4.7 & 0.0 & 0.0 & 3.0 & $\sim$0.08\\
SmolVLA~\citep{shukor2025smolvla} & 2.0 & 10.0 & 0.0 & 0.0 & 3.0 & 0.45\\
$\pi_0$~\citep{black2025pi0} & 9.3 & 6.0 & \hs 1.3 & 0.0 & 4.2 & 3.3\\
$\pi_{0.5}$~\citep{intelligence2025pi05} & \hs 26.7 & \hb 14.0 & \hb 13.3 & \hb 12.7 & \hb 16.7 & $\sim$3.4\\
\midrule
\textbf{DP w/ RoboWorld4D} & \textbf{25.3} & \textbf{5.3} & \textbf{0.0} & \textbf{0.0} & \textbf{7.7} & \textbf{0.39}\\
\textbf{DiT w/ RoboWorld4D} & \hb\textbf{48.7} & \hs\textbf{12.7} & \textbf{0.0} & \textbf{0.0} & \hs\textbf{15.3} & \textbf{0.40}\\
\bottomrule
\end{tabular}}
\end{table}

\section{Computational Measurements}
\label{sec:supp_cost}
Because the scene is encoded once, additional queries are cheap: on an RTX PRO 6000 the default 366-query call takes 16.8\,ms, of which 5.2\,ms is the scene encoding shared by every layout and 1.8\,ms the weighted Kabsch registration in RMC.
Table~\ref{tab:query_budget} lists the query layouts of Figure~\ref{fig:query_cost} together with their memory use.
On the RTX 5090 used for the comparisons in Sections~\ref{sec:forecast_rf4d} and~\ref{sec:realworld} (bf16, batch one, camera and I/O excluded), the WM time grows with the number of query points from 18.4\,ms (128) to 21.1\,ms (256), 28.1\,ms (512) and 41.6\,ms (1024), with 25.6\,ms for the default 366-query goal flow.
RMC is the only physical component used at inference; gripper non-penetration and acceleration are evaluated only during training, where the forward passes of RMC, gripper non-penetration and acceleration take 71.3, 8.5 and 0.65\,ms of a 2.08\,s optimizer step.
RoboFlow4D reports 0.68\,s planning plus 0.20\,s policy on an RTX 6000~\citep{lin2026roboflow4d}.

\begin{table}[t]
\centering\small
\newcommand{\hb}{\cellcolor{blue!20}}\newcommand{\hs}{\cellcolor{blue!8}}
\caption{\textbf{Query layouts at deployment.} One world model, no retraining; 100 held-out LIBERO-Spatial windows; RTX PRO 6000, bf16, batch one. Prediction error (next second) on a fixed $64{\times}64$ lattice, each point read from its nearest query; WM time includes the 5.2\,ms encoding. {\setlength{\fboxsep}{1pt}\protect\colorbox{blue!20}{Best} and \protect\colorbox{blue!8}{second best} per column.}}\label{tab:query_budget}
\setlength{\tabcolsep}{3pt}
\resizebox{\linewidth}{!}{%
\begin{tabular}{lrrrr}
\toprule
 & \multicolumn{2}{c}{Error (cm)} & & \\
\cmidrule(lr){2-3}
Layout (queries) & Scene & Gripper & WM (ms) & Mem. (GB)\\
\midrule
Regular grid (64) & 0.52 & 2.38 & \hb 12.6 & \hb 0.85\\
Regular grid (144) & 0.40 & 1.56 & \hs 12.9 & \hs 0.89\\
Regular grid (256) & 0.37 & 1.18 & 15.0 & 0.93\\
Regular grid (1024) & \hb 0.31 & \hs 0.97 & 30.8 & 1.26\\
\midrule
Foveal (256) & 0.38 & 0.99 & 15.0 & 0.93\\
Grid + foveal + gripper (366) & \hs 0.35 & \hb 0.94 & 16.8 & 0.99\\
\bottomrule
\end{tabular}}
\end{table}

\section{FR3 Recording and Per-Task Accuracy}
\label{sec:supp_hardware}
The four tasks use an FR3 with a Robotiq 2F-85 gripper, D455 agent-view RGB-D and D405 wrist RGB, sampled at 10\,Hz.
Agent-view $848\times480$ images are padded to square before resizing to 128/256 pixels.
The WM uses four history frames and a ten-step horizon; a $32\times32$ stored query grid supplies tracked labels with anchors every four steps.
Forward kinematics and URDF geometry label robot points.
CoTracker3 tracks other pixels, which are lifted with depth corrected as $(z-0.0109)/0.9918$.
Kinematic robot links and SAM-derived object masks provide body identities for the reference tracks, the evaluation and the figures; no mask is a world-model input or training target. Link collision geometry supports gripper non-penetration supervision.
Table~\ref{tab:realworld_wm_tasks} splits the 142-window errors of Section~\ref{sec:realworld} by task.
The two drawer tasks have the largest errors, 1.80 and 2.01\,cm over all points and 6.97 and 4.96\,cm on the gripper at the subtask end, where the gripper meets an articulated front; the pick-and-place and cup tasks stay at 1.31--1.61\,cm and 2.76--3.10\,cm.

\begin{table}[t]
\centering\small
\caption{\textbf{Real-world WM error per task (cm).} One real-robot WM for all tasks; reconstruction error over the observed frames, prediction error over the next second, and gripper error at the stage end, against kinematic and tracked RGB-D references. The All row is the 142-window aggregate reported in the main text.}\label{tab:realworld_wm_tasks}
\setlength{\tabcolsep}{3.5pt}
\begin{tabular}{lrrrrr}
\toprule
 & \multicolumn{2}{c}{All points} & \multicolumn{3}{c}{Gripper}\\
\cmidrule(lr){2-3}\cmidrule(lr){4-6}
Task & Recon. & Pred. & Recon. & Pred. & End\\
\midrule
Pick-and-place & 0.50 & 1.61 & 0.62 & 1.23 & 2.76\\
Cup insertion & 0.41 & 1.31 & 1.30 & 1.81 & 3.10\\
Cup into drawer & 0.83 & 2.01 & 1.71 & 2.80 & 4.96\\
Close drawer & 0.69 & 1.80 & 1.87 & 2.27 & 6.97\\
\midrule
All & 0.64 & 1.72 & 1.46 & 2.20 & 4.44\\
\bottomrule
\end{tabular}
\end{table}

\begin{figure*}[p]
\centering
\includegraphics[width=\linewidth]{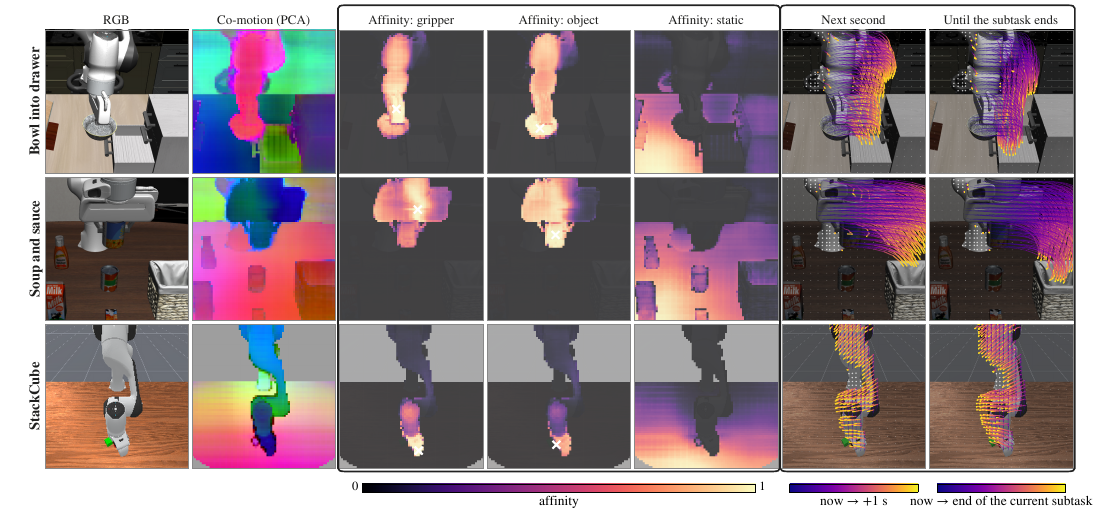}
\caption{\textbf{All outputs of the world model at one decision in simulation.}
Rows: two LIBERO-Long tasks and StackCube, each at one decision of a closed-loop episode of DP w/ RoboWorld4D.
Columns: input frame, PCA colors of the learned co-motion embedding, affinity fields of a gripper, an object and a static query (crosses; the static query lies just below the crop), the forecast over the next second, and the goal flow to the end of the current subtask.
All colors and tracks are model outputs.}
\label{fig:rigid_embedding_full}
\end{figure*}

\begin{figure*}[p]
\centering
\includegraphics[width=\linewidth]{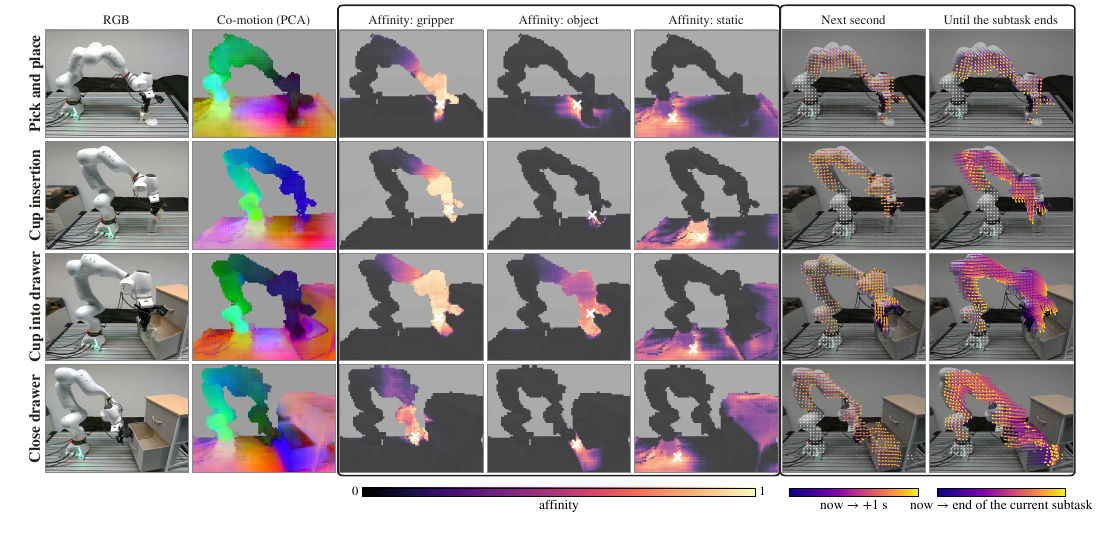}
\caption{\textbf{All outputs of the world model at one decision on the FR3.}
Rows: one held-out demonstration of each task.
Columns as in Figure~\ref{fig:rigid_embedding_full}; the forecast over the next second uses the recorded next actions.
All colors and tracks are model outputs.}
\label{fig:rigid_embedding_real}
\end{figure*}

\section{Goal Flows over Full Episodes}
\label{sec:supp_rollouts}
\begin{figure*}[p]
\centering
\includegraphics[width=0.92\linewidth]{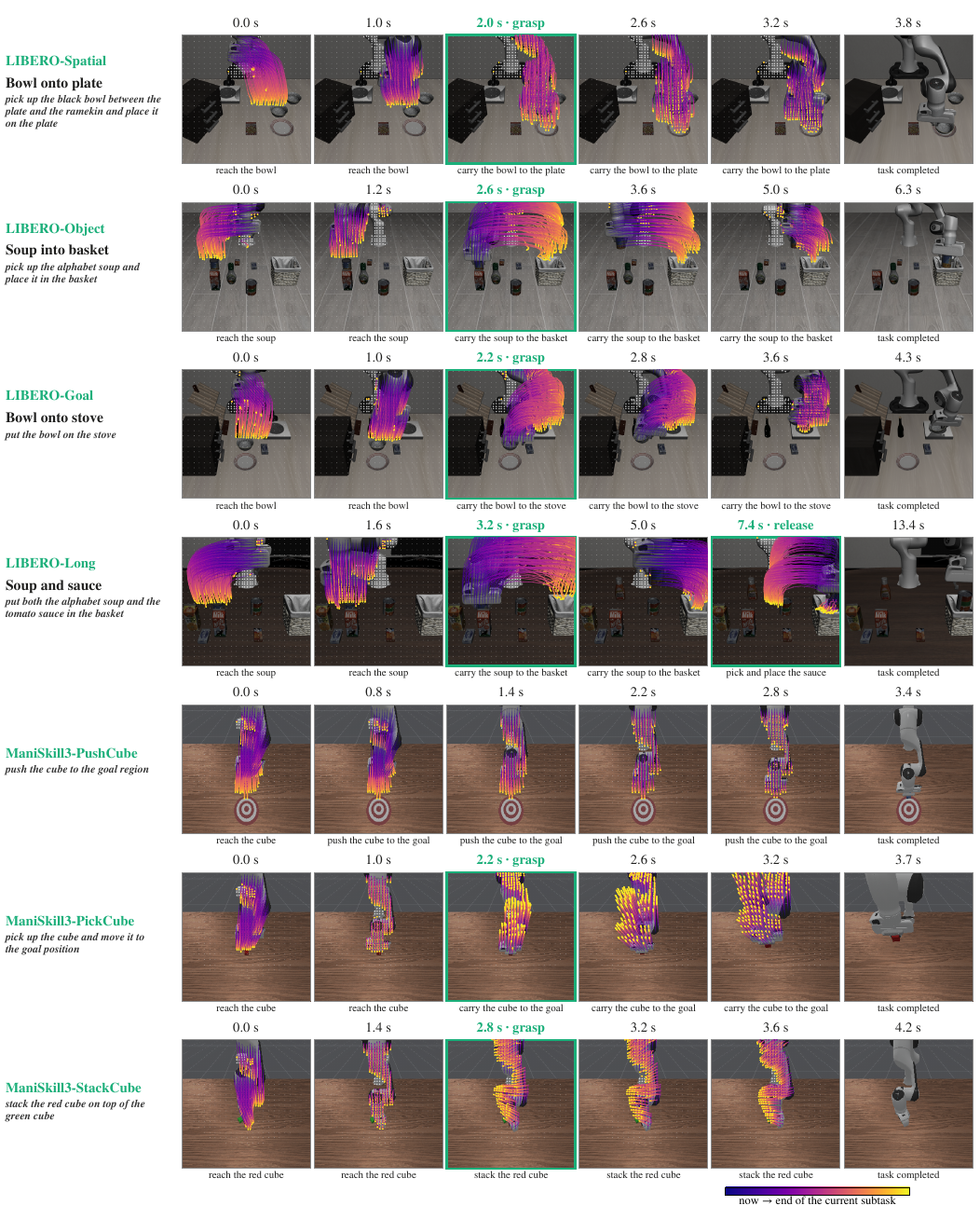}
\caption{\textbf{Goal flows over closed-loop episodes in simulation.}
Rows: one task of each LIBERO suite and each ManiSkill3 task.
Columns: start, approach, grasp, transport, release and the frame at task success; green outlines mark the first decision 0.2\,s after the gripper command switches. Episodes end as soon as the task succeeds, so the gripper may stay closed (LIBERO-Spatial, LIBERO-Goal, PickCube) or open only in the last 0.2\,s (LIBERO-Object, StackCube); the fourth and fifth columns then split the transport. PushCube has no gripper command change, so its columns are spaced nearly evenly in time.
Labels below the panels name the subtask being executed.}
\label{fig:supp_rollout_sim}
\end{figure*}

\begin{figure*}[p]
\centering
\includegraphics[width=\linewidth]{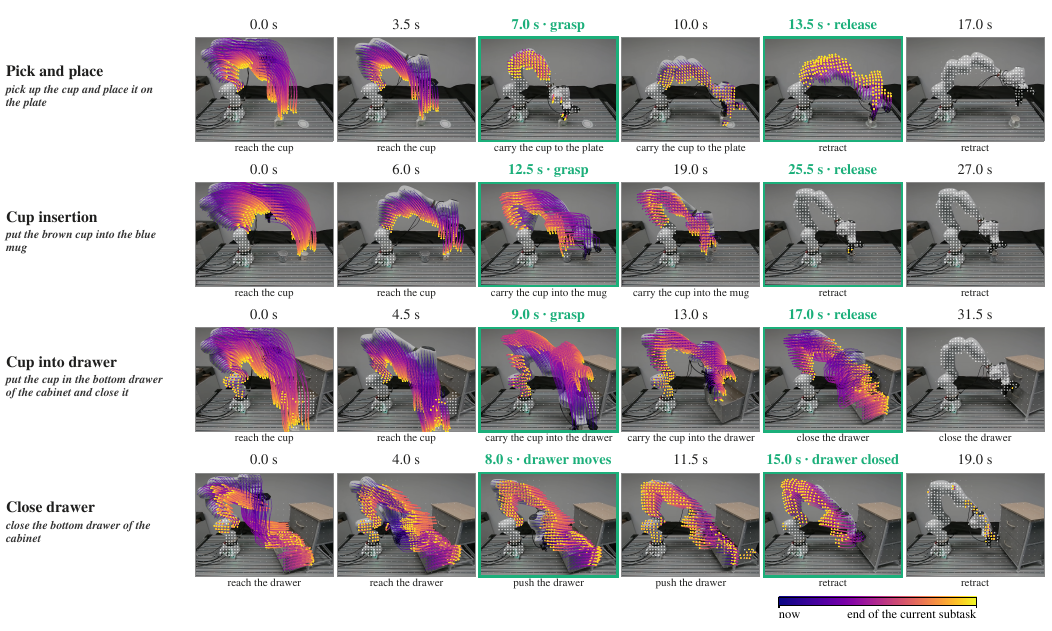}
\caption{\textbf{Goal flows on the FR3.} Rows: the four tasks; columns: decisions along one held-out demonstration from the start to task completion. Green outlines mark the first decision after a gripper command change; Close drawer has none, so its outlines mark when the drawer starts and stops moving.}
\label{fig:supp_rollout_real}
\end{figure*}

We follow closed-loop episodes of DP w/ RoboWorld4D from the first decision to task completion, on one task of each LIBERO suite and each ManiSkill3 task (Figure~\ref{fig:supp_rollout_sim}); for each task we show the first successful episode in the order of initial states or seeds.
At every decision, the world model predicts the goal flow from the current frames and the executed action history, and the policy reads it to generate the next action chunk; when the gripper command switches, the goal flow moves on to the end of the next stage.
On the FR3, the real-world model predicts goal flows along held-out demonstrations of the four tasks from the recorded frames and executed actions (Figure~\ref{fig:supp_rollout_real}).
Track colors run from purple (now) to yellow (stage end), as in Figure~\ref{fig:coherence}.

\looseness=-1 Each row keeps one camera crop.
Queries cover every robot link, located by forward kinematics, and the manipulated objects; tracks are drawn on an even lattice of the bodies that move and start at the model's own estimate of the current position.
Tracks starting more than 0.94\% of the image width from their query pixel (8 pixels on the FR3) are not drawn (at most 4 per FR3 panel, 33 in simulation), nor are jagged tracks whose last keyframe jumps by more than 3\,cm or that turn back by more than $120^\circ$ twice (at most 10 per panel); points moving less than 1\,cm are drawn as dots.

\section{Co-Motion Embeddings and Affinities}
\label{sec:supp_embedding}
RMC couples queries through the learned rigid co-motion embedding $\ve$ and the motion affinities computed from it (Section~\ref{sec:physics}).
Figures~\ref{fig:rigid_embedding_full} and~\ref{fig:rigid_embedding_real} show, at one decision of each task, the embedding and the affinities next to the goal flow and the next-second forecast (fixed-horizon mode) of the same world model.
Affinities use a shared 0--1 magma scale, composited over RGB (affinity alpha 0.85, RGB alpha 0.35).
PCA channels are scaled separately by their 2nd/98th percentiles and do not denote persistent instance identities.
The affinity of the static query covers parts of the table, and the affinity of the object query covers the object and, when it is grasped, often the gripper that holds it.

\end{document}